\documentclass[11pt]{article}
\usepackage[margin=1in]{geometry}
\usepackage{amsmath,amssymb,amsthm,mathtools}
\usepackage{makecell}
\usepackage[colorlinks=true,citecolor=blue,linkcolor=black,urlcolor=black]{hyperref}
\newtheorem{theorem}{Theorem}[section]
\newtheorem{proposition}[theorem]{Proposition}
\newtheorem{lemma}[theorem]{Lemma}
\newtheorem{corollary}[theorem]{Corollary}
\theoremstyle{definition}
\newtheorem{assumption}{Assumption}[section]
\newcommand{\E}{\mathbb E}
\newcommand{\R}{\mathbb R}
\newcommand{\law}{\mathcal L}
\newcommand{\ip}[2]{\langle #1,#2\rangle}
\newcommand{\norm}[1]{\lVert #1\rVert}
\newcommand{\Lip}{\operatorname{Lip}}
\newcommand{\Cov}{\operatorname{Cov}}
\newcommand{\sg}{\operatorname{sg}}
\newcommand{\dd}{\mathrm d}
\newcommand{\push}{_{\#}}
\DeclareMathOperator{\gap}{gap}

\title{An End-to-End Error Analysis of MeanFlow for One-Step Generative Modeling}
\author{
Xiaoyu Wang\thanks{FinTech Thrust, Hong Kong University of Science and Technology (Guangzhou), Guangzhou, Guangdong, People's Republic of China; \texttt{xiaoyuwang@hkust-gz.edu.cn}}
  \and
  Yingli Wang\thanks{School of Mathematical Sciences, Fudan University, Shanghai, People's Republic of China; \texttt{yingliwang@fudan.edu.cn}}
  \and
  Lingjiong Zhu\thanks{Department of Mathematics, Florida State University, Tallahassee, Florida, United States of America; \texttt{zhu@math.fsu.edu}}}
\date{\today}
\begin{document}
\maketitle

\begin{abstract}
The MeanFlow model enables one-step generative modeling by learning the average
velocity over a time interval. We establish a finite-sample Wasserstein
error bound for the model trained with the original unweighted
stop-gradient update. The fixed hidden layers of our neural network
compute tensor-product quadratic B-splines. For a given destination
time, we train only the constrained linear output layer using
independent draws of data, time, and Gaussian noise. A characteristic energy
identity controls the error at the initial sampling time. This
identity yields an oracle inequality in terms of approximation error,
statistical error, and a computable empirical variational-inequality gap.
For any bounded-support target, including singular laws, a single
learned map attains a high-probability 2-Wasserstein error of order
$(\log n)^{-1/2}$ with a suitable stopping time and optimization
accuracy, where $n$ is the sample size. At a fixed positive stopping time, the error in estimating
the intermediate distribution has statistical rate $n^{-1/(d+3)}$ up
to logarithmic factors, where $d$ is the
data dimension. Analogous bounds hold for a fixed
finite composition of learned maps. Under full-interval regularity
of the instantaneous velocity, the polynomial rate holds for a
direct noise-to-data step.
\end{abstract}

\section{Introduction}

The problem of constructing mappings between two probability distributions 
that transform samples from a prior distribution to a target distribution 
has received significant attention in recent years, largely due to its applications in generative AI \cite{ruthotto2021introduction, arjovsky2017wasserstein}. 
Normalizing flows (NFs) transform a simple base distribution, typically
a standard Gaussian, through a sequence of invertible, differentiable
maps parameterized by neural networks
\cite{rezende2015flows,dinh2017realnvp,papamakarios2021flows}.
Continuous normalizing flows (CNFs) define the transport map by evolving
an ordinary differential equation (ODE) whose velocity field is
parameterized by a neural network \cite{chen2018neuralode,grathwohl2019ffjord}.
Flow matching (FM) trains this field by regressing on velocities along
prescribed probability paths, including diffusion paths, without solving
the ODE during training \cite{lipman,tong2024cfm}. Stochastic interpolants
give a related regression objective \cite{albergo2023interpolants},
and rectified flow uses repeated fitting to straighten trajectories
and enable sampling with fewer integration steps \cite{liu2023rectified}.

Next, we formally introduce the flow matching model. Let $X\sim\mu$ be a data vector in $\R^d$ with finite second moment, and let
$G\sim\mathcal N(0,I_d)$ be independent of $X$. For the linear
interpolant studied here, define
\begin{equation}
 Z_t=(1-t)X+tG,\qquad V=G-X,\qquad
 v(z,t)=\E[V\mid Z_t=z],\qquad t\in[0,1].
 \label{eq:interpolation}
\end{equation}
Thus $Z_0=X$ and $Z_1=G$. Let $t\in[0,1]$ be a random time
independent of $(X,G)$ and let $v_\theta(Z_t,t)$ be square-integrable.
Flow matching (FM) uses the marginal velocity $v(Z_t,t)$ as its
regression target. Conditional flow matching (CFM) uses the observed
velocity $V=G-X$ along the line from $X$ to $G$. Indeed, for $t>0$
the velocity conditional on $X=x$ is $(z-x)/t$, which equals $V$
at $(z,x)=(Z_t,X)$. The FM and conditional FM losses are
\begin{align}
 \mathcal L_{\rm FM}(\theta)
 &=\E\left[\norm{v_\theta(Z_t,t)-v(Z_t,t)}^2\right],
 \label{eq:fm-loss}\\
 \mathcal L_{\rm CFM}(\theta)
 &=\E\left[\norm{v_\theta(Z_t,t)-V}^2\right].
 \label{eq:cfm-loss}
\end{align}
Lipman et al.~\cite[Theorem~2]{lipman} establish the equivalence of
these losses for paths with positive marginal densities. For
\eqref{eq:interpolation}, the equivalence follows by conditioning
even when $\mu$ is singular. Indeed, $\E[V\mid Z_t,t]=v(Z_t,t)$ gives
\[
 \E\left[\ip{v_\theta(Z_t,t)-v(Z_t,t)}{V-v(Z_t,t)}\right]=0.
\]
Expanding the square in \eqref{eq:cfm-loss} and using \eqref{eq:fm-loss} yields
\[
 \mathcal L_{\rm CFM}(\theta)
 =\mathcal L_{\rm FM}(\theta)
 +\E\left[\norm{V-v(Z_t,t)}^2\right].
\]
The last term is independent of $\theta$. Thus training with
$\mathcal L_{\rm CFM}$ gives the same population minimizers and,
wherever defined, the same parameter gradients as training with
$\mathcal L_{\rm FM}$. Over all square-integrable fields, the common
minimizer is $v$ almost everywhere under the training law.

On intervals where $v$ is continuous and uniformly spatially Lipschitz,
the ODE
\begin{equation}
 \frac{\dd z_q}{\dd q}=v(z_q,q),\qquad z_t=z,
 \label{eq:fm-ode}
\end{equation}
defines a flow $\Phi_{r,t}(z)=z_r$. Under the assumptions below,
this flow transports $\law(Z_t)$ to $\law(Z_r)$ on the relevant
sampling interval. The sampling direction is from $t=1$ toward the data time $r=0$.
In practice, solving the ODE with the estimated velocity requires
a numerical integration scheme and multiple network evaluations.

Despite the popularity, flow matching relies
on integration of the
learned flow for the inference. 
To avoid the integration and accelerate the inference, 
MeanFlow model \cite{geng} is recently proposed
that can achieve one-step generation.
MeanFlow model \cite{geng} learns the average velocity over an interval
$[r,t]$, where $0\le r<t\le1$. Whenever the flow is defined on $[r,t]$, the exact average velocity is
\begin{equation}
 \label{eq:meanflow-exact}
 u_*(z,r,t)
 =\frac{z-\Phi_{r,t}(z)}{t-r}
 =\frac{1}{t-r}\int_r^t v(\Phi_{q,t}(z),q)\,\dd q .
\end{equation}
For continuous $v$ and its flow, $u_*(z,t,t)=v(z,t)$ by continuity.
A candidate $u$ defines the finite-time sampling map
\[
 z\longmapsto z-(t-r)u(z,r,t).
\]
In particular, the learned map from noise to data can be evaluated as
$G-u(G,0,1)$ in a single network evaluation. For a differentiable flow, the composition identity
$\Phi_{r,t+h}(\Phi_{t+h,t}(z))=\Phi_{r,t}(z)$ gives
\[
 \partial_t\Phi_{r,t}(z)+D_z\Phi_{r,t}(z)v(z,t)=0
\]
with $r$ fixed.
Applying this derivative to
$\Phi_{r,t}(z)=z-(t-r)u_*(z,r,t)$ gives the MeanFlow model identity
\begin{equation}
 u_*=v-(t-r)(\partial_t u_*+D_z u_*\,v).
 \label{eq:meanflow-identity}
\end{equation}
Let $(r,t)$ be independent of $(X,G)$, with $0\le r<t\le1$.
For a velocity vector $D\in\R^d$, define the regression target
\begin{equation}
 \tau_u(z,r,t;D)
 =D-(t-r)\left(\partial_t u(z,r,t)+D_z u(z,r,t)D\right),
 \label{eq:mf-target}
\end{equation}
where $\partial_t$ holds $z$ and $r$ fixed. Write $U_\theta=u_\theta(Z_t,r,t)$
and $\tau_\theta(D)=\tau_{u_\theta}(Z_t,r,t;D)$. The unconditional
and conditional MeanFlow model losses are, respectively,
\begin{equation}
 \begin{aligned}
  \mathcal L_{\rm MF}(\theta)
    &=\E\left[\norm{U_\theta-\sg\left(\tau_\theta(v(Z_t,t))\right)}^2\right],\\
  \mathcal L_{\rm CMF}(\theta)
    &=\E\left[\norm{U_\theta-\sg\left(\tau_\theta(V)\right)}^2\right] .
 \end{aligned}
 \label{eq:original}
\end{equation}
The stop-gradient operator $\sg$ leaves its argument unchanged in
the forward evaluation and holds it fixed when differentiating
with respect to $\theta$.

Since $\tau_\theta(D)$ is affine in $D$ and
$\E[V\mid Z_t,r,t]=v(Z_t,t)$, we have
\[
 \E[\tau_\theta(V)\mid Z_t,r,t]=\tau_\theta(v(Z_t,t)).
\]
The parameter Jacobian $D_\theta U_\theta$ is measurable with
respect to $(Z_t,r,t)$. Let $\nabla_\theta$ denote differentiation
with the target held fixed. Assuming the expectations exist,
conditioning on $(Z_t,r,t)$ gives the gradient identity of
Rapakoulias et al.~\cite[Proposition~1]{rapakoulias}
\begin{equation}
 \begin{aligned}
  \nabla_\theta\mathcal L_{\rm CMF}(\theta)
   &=2\E\left[(D_\theta U_\theta)^\top(U_\theta-\tau_\theta(V))\right]\\
   &=2\E\left[(D_\theta U_\theta)^\top
                    (U_\theta-\tau_\theta(v(Z_t,t)))\right]
    =\nabla_\theta\mathcal L_{\rm MF}(\theta).
 \end{aligned}
 \label{eq:mf-gradients}
\end{equation}
Thus using the observable $V=G-X$ in place of $v(Z_t,t)$ preserves
the population stop-gradient update.
We study how accurately a map trained on finitely many conditional
draws reproduces the target distribution.
\subsection{Statistical error in flow matching}

Benton et al.~\cite{benton} bound the distributional error in terms of
the $L^2$ error and spatial Lipschitz constant of the learned velocity.
For the exact flow of the learned ODE, Fukumizu et al.~\cite{fukumizu}
establish almost minimax rates in $\mathcal{W}_p$ for $1\le p\le 2$
under suitable smoothness and interpolation conditions.
Zhou and Liu~\cite{zhou} give an end-to-end analysis
for Gaussian-to-data flow matching on bounded supports. Their proof
combines a neural approximation on a growing spatial domain, control of
the empirical regression error, stability of the learned ODE, and
early-stopping and discretization bounds. We use their approximation,
concentration, and early-stopping strategy as a starting point.

Several results describe how further assumptions or training choices
affect statistical rates. Gao et al.~\cite{gao} use Gaussian-channel regularity to
control the instantaneous field up to the data endpoint. Their expected
and high-probability $\mathcal W_2$ bounds include Euler discretization.
Gao and Jiao~\cite{gaojiao} derive both
high-probability and expected $\mathcal{W}_2$ rates for smooth positive densities
on a compact cube, distinguish the number of data observations from the
number of interpolation draws, and analyze Runge--Kutta sampling.
Chakraborty et al.~\cite{chakraborty} analyze a stochastic sampler and obtain
high-probability $\mathcal{W}_p$ bounds governed by the target's Wasserstein
dimension. Gaur et al.~\cite{gaur} study finite
optimization and sample complexity for instantaneous-velocity flow
matching, and He et al.~\cite{he} analyze gradient descent and statistical
generalization for an overparameterized two-layer velocity model.

Table~\ref{tab:fm-comparison} compares the Wasserstein distances between
the samplers' output laws and the data law $\mu$. Under bounded support
alone, Zhou and Liu~\cite[Theorem~1.6]{zhou} prove consistency by stopping
$(\log n)^{-1/6}$ time units before the data endpoint and using an Euler
grid with maximum step size $\mathcal O(n^{-1/(d+5)})$.
For MeanFlow, let $a_n=(1+c\sqrt{\log n})^{-1}$ with $c>0$ sufficiently
small. Corollary~\ref{cor:log} gives a $\mathcal W_2$ bound of order
$(\log n)^{-1/2}$ for a single step to $a_n$. The same rate holds for
any fixed number of steps.

MeanFlow learns a finite-time map, so we can couple the learned and
exact maps at the same initial state. The statistical difficulty lies
in controlling their difference using the stop-gradient training
equation. Under Assumption~\ref{ass:full}, this approach also gives a
polynomial rate for a single step to the data endpoint
(Theorem~\ref{thm:smooth}).

\begin{table}[t]
\centering
\small
\setlength{\tabcolsep}{4pt}
\renewcommand{\cellgape}{\Gape[2pt][2pt]}
\begin{tabular*}{\linewidth}{@{\extracolsep{\fill}\hspace{\tabcolsep}}c|c|c|c|c}
\hline
Reference & Main assumptions & \makecell{End-to-end\\analysis}
  & Sampler & Wasserstein error \\
\hline
\makecell{\cite{benton}\\Thm.~1}
  & \makecell{Smooth flows, $L^2$ velocity\\error $\le\varepsilon$, $\Lip_x(\widehat v_t)\le L_t$}
  & $\times$ & Exact ODE
  & $\mathcal{W}_2\le\varepsilon\exp\!\bigl(\int_0^1 L_t\,\dd t\bigr)$ \\
\hline
\makecell{\cite{fukumizu}\\Thm.~9}
  & \makecell{Besov density of order $s$\\bounded away from zero\\on a cube, $d\ge2$, (A1)--(A5)}
  & $\times$ & \makecell{Exact ODE,\\early stopping}
  & \makecell{$\E[\mathcal{W}_p]=\mathcal O(n^{-\beta})$, $1\le p\le2$\\[2pt]
              $\displaystyle\beta=\frac{s+(2\kappa)^{-1}-\nu}{2s+d}$} \\
\hline
\makecell{\cite{zhou}\\Thm.~1.6}
  & Bounded support
  & $\checkmark$ & \makecell{Euler,\\early stopping}
  & $\mathcal{W}_2\xrightarrow{\mathbb P}0$ \\
\hline
\makecell{\cite{zhou}\\Thm.~1.7}
  & \makecell{Bounded support and\\Lipschitz target score}
  & $\checkmark$ & \makecell{Euler,\\early stopping}
  & \makecell{$\mathcal{W}_2=\widetilde{\mathcal O}\left(n^{-1/[3(d+5)]}\right)$\\with probability $\ge 1-n^{-1}$} \\
\hline
\makecell{\cite{gao}\\Thm.~3.1}
  & \makecell{Gaussian-channel regularity\\of integer order $m\ge2$}
  & $\checkmark$ & \makecell{Euler to the\\data endpoint}
  & \makecell{$\mathcal{W}_2=\widetilde{\mathcal O}\left(n^{-m/(d+2m)}\right)$\\with probability $\ge 1-n^{-2}$} \\
\hline
\makecell{\cite{chakraborty}\\Thm.~6}
  & \makecell{Support in $[0,1]^d$,\\interpolation satisfying D1,\\$q>d_p^*(\mu)$, $p\ge1$}
  & $\checkmark$ & \makecell{Discretized SDE,\\early stopping\\and truncation}
  & \makecell{$\mathcal{W}_p\lesssim n^{-1/q}+\left(\frac{\log(1/\delta)}{n}\right)^{1/(2p)}$\\[2pt]
              with probability $\ge 1-\delta$} \\
\hline
\makecell{Ours\\Cor.~\ref{cor:log}}
  & \makecell{Bounded support\\(Assumption~\ref{ass:bounded})}
  & $\checkmark$ & \makecell{One MeanFlow\\step to $a_n>0$}
  & \makecell{$\mathcal{W}_2=\mathcal O\left((\log n)^{-1/2}\right)$\\with probability $\ge 1-n^{-2}$} \\
\hline
\makecell{Ours\\Thm.~\ref{thm:smooth}}
  & \makecell{Full-interval $C^2$ regularity\\and bounded $D_zv$\\(Assumption~\ref{ass:full})}
  & $\checkmark$ & \makecell{One MeanFlow\\step to $t=0$}
  & \makecell{$\mathcal{W}_2=\widetilde{\mathcal O}\left(n^{-1/(d+3)}\right)$\\with probability $\ge 1-n^{-2}$} \\
\hline
\end{tabular*}
\caption{Wasserstein error bounds for flow matching and MeanFlow.}
\label{tab:fm-comparison}
\smallskip
\begin{minipage}{\linewidth}
\footnotesize
Here $\mathcal{W}_p=\mathcal \mathcal{W}_p(\widehat\mu,\mu)$ for the sampler's output law
$\widehat\mu$, and $\widetilde{\mathcal O}$ suppresses logarithmic factors in $n$.
A check mark indicates that the analysis covers estimation from $n$ data
samples and sampling with finitely many network evaluations.
In \cite{fukumizu}, the noise scale decays as $t^\kappa$ near the data
endpoint, $\kappa\ge1/2$, and $\nu>0$ is arbitrarily small.
In \cite{chakraborty}, $d_p^*(\mu)$ is the upper $p$-Wasserstein dimension.
Both MeanFlow bounds use Assumption~\ref{ass:sampling} and an empirical gap
of at most $n^{-2/(d+3)}$ per fit.
\end{minipage}
\end{table}

\subsection{Convergence of consistency models and flow-map methods}

Consistency models learn a function that is constant along a probability-flow
trajectory and returns its data-side endpoint. The original framework supports
both distillation and direct training \cite{song}. Song and Dhariwal~\cite{songdhariwal}
analyze the teacher update used in direct training, and Lu and Song~\cite{lusong}
develop a stable continuous-time formulation. On sampling guarantees,
Lyu et al.~\cite{lyu} prove one-step and multistep $\mathcal{W}_2$ bounds conditional on score
accuracy, consistency error, and regularity. Li et al.~\cite{li} analyze a sequential
teacher-free consistency-training scheme in $\mathcal{W}_1$, with explicit dependence
on its time grid and assumed estimation and approximation errors.
Spagnoletti et al.~\cite{spagnoletti} study compositions of noising and approximate denoising
maps under stability and one-step accuracy conditions. These results
describe how given training errors propagate to a generated distribution.

Two-time flow maps extend the fixed-endpoint description. Boffi et al.~\cite{boffimap}
develop Eulerian and Lagrangian flow-map objectives, and Boffi et al.~\cite{boffi}
give population Wasserstein bounds for their self-distillation schemes.
Rapakoulias et al.~\cite[Theorem~1]{rapakoulias} give a one-step MeanFlow model guarantee under
control of the population Eulerian residual at the sampling destination.
The finite-sample estimation of the map from the stop-gradient
update is the question addressed here.

The stop-gradient objective also has a distinct optimization literature.
Geng et al.~\cite{gengimproved} reformulate the regression target to improve
stability, and Lu and Wang~\cite{luwang} analyze the role of conditional velocities
in gradient variance. Kim et al.~\cite{kimconsistency} study the stationary equations
under conditional velocity supervision and identify finite-batch
perturbations of the consistency update. Shen et al.~\cite{shen} characterize the population stationary
map and analyze functional semi-gradient flow, including MeanFlow model.
Nath et al.~\cite{stability} study functional convergence and normalized finite
updates. In particular, their Appendix~B.4 contains the characteristic
integration-by-parts identity that we specialize to a single sampling
interval. We use its boundary term to control finite-sample statistical
error at the initial sampling time.

\subsection{Contributions}

We analyze the original unweighted MeanFlow stop-gradient update
with a fixed destination and $n$ independent training draws per fit
as in Assumption~\ref{ass:sampling}.
\begin{enumerate}
 \item \textbf{Approximation of the mean velocity and its derivatives.}
 Section~\ref{sec:approximation} constructs a network whose fixed hidden
 layers compute tensor-product quadratic B-splines. Linear constraints
 on the output weights bound the field and its first derivatives
 uniformly. For a compactly supported $C^2$ field $f$ and mesh size $h$,
 Lemma~\ref{lem:spline} gives a spline $b_f$ satisfying
 \[
  \norm{b_f-f}_\infty=\mathcal O(h^2),\qquad
  \norm{Db_f-Df}_\infty=\mathcal O(h).
 \]
 The second estimate controls the derivatives in the MeanFlow target
 \eqref{eq:mf-target}.

 \item \textbf{Generalization at the initial sampling time.}
 Section~\ref{sec:generalization} measures optimization error by the
 empirical gap \eqref{eq:weight-gap}, computable by a single linear
 program. Let $b_*$ and $\widehat b$ denote the exact and fitted fields
 in the normalized coordinates of \eqref{eq:parameterization} and
 \eqref{eq:target}. For bounded-support data, a fixed destination
 $r>0$ and fixed $\delta\in(0,1)$, Proposition~\ref{prop:interval}
 gives, with probability at least $1-\delta$,
 \[
  \left(\norm{\widehat b-b_*}_\ell^2+\norm{\widehat b-b_*}_U^2\right)^{1/2}
  \le C\sqrt{\eta}+C_{r,\delta}(1+\log n)^p n^{-1/(d+3)}
 \]
 for every fit with gap at most $\eta$. The two norms measure $L^2$
 error at the initial time $\ell$ and under uniform time averaging,
 respectively. The bound is independent of $\ell$, even though the
 training law assigns this time probability zero.

 \item \textbf{One-step and few-step sampling.}
 Section~\ref{sec:sampling} gives the following $\mathcal W_2$ rates
 with probability at least $1-n^{-2}$ when each empirical gap is at most
 $n^{-2/(d+3)}$. For bounded-support targets and any fixed number of
 steps, Theorem~\ref{thm:one} and Corollary~\ref{cor:few} give the rate
 $\widetilde{\mathcal O}(n^{-1/(d+3)})$ for the intermediate law
 $\law(Z_a)$ at fixed $a\in(0,1)$. Choosing $a=(1+c\sqrt{\log n})^{-1}$
 with $c>0$ sufficiently small yields the rate $\mathcal O((\log n)^{-1/2})$
 for $\mu$, including the stopping bias (Corollary~\ref{cor:log}).
 Under Assumption~\ref{ass:full}, a single step to time zero attains
 $\widetilde{\mathcal O}(n^{-1/(d+3)})$ for $\mu$ (Theorem~\ref{thm:smooth}).
\end{enumerate}

\paragraph{Proof strategy.}
In Section~\ref{sec:proofs} we prove the approximation bounds in
Lemma~\ref{lem:spline} by using affine reproduction to cancel the
constant and linear terms in the Taylor expansion of $f$.
Proposition~\ref{prop:loss_trace} explains why we analyze the
stop-gradient update at a fixed destination.
The difference between the scalar losses in \eqref{eq:original} can
depend on $D_z u_\theta$, and averaging the residual over destinations
can miss a positive sampling error at a prescribed destination.
To prove Proposition~\ref{prop:interval}, we use the linear output layer
and Proposition~\ref{prop:update} to test the empirical update against
the difference between the fit and a comparison spline. The empirical
gap bounds this pairing. For the population update, integration by
parts along characteristics gives a boundary term that controls the
error at the initial sampling time (Lemma~\ref{lem:energy}).
Combining this identity with Bernstein's inequality gives the oracle
inequality \eqref{eq:oracle} of Proposition~\ref{prop:oracle}.
We apply Lemma~\ref{lem:spline} to a smooth cutoff of the exact field.
Choosing $h=\lceil n^{1/(d+3)}\rceil^{-1}$ then balances the squared
derivative error of order $h^2$ with the statistical term of order
$h^{-(d+1)}/n$ up to logarithmic factors. Finally, we couple the
learned and exact maps at the same initial state to bound their
$\mathcal W_2$ error and use \eqref{eq:interval-lip} to propagate
this error through subsequent steps.

\section{Preliminaries}\label{sec:preliminaries}

\paragraph{Notation.}
Let $d\ge1$ and use $(X,G,Z_t,V,v)$ as in \eqref{eq:interpolation}.
We write $\ip{\cdot}{\cdot}$ and $\norm{\cdot}$ for the Euclidean
inner product and norm, $\norm{x}_\infty=\max_{1\le i\le m}|x_i|$
for $x\in\R^m$, and $a_+=\max\{a,0\}$ for $a\in\R$.
For a field $f(y,s)$, $D_y f$ is the spatial Jacobian and
$Df=(D_y f,\partial_s f)$ is the full space-time derivative.
We use the induced operator norm for derivatives and write
$\norm{f}_\infty$ for the supremum of $\norm{f}$ over its domain.
For $U\sim\mu$, we write $\law(U)=\mu$ and $T\push\mu=\law(T(U))$.
For probability laws $\mu_1,\mu_2$ with finite second moments, the
squared 2-Wasserstein distance is
\[
 \mathcal W_2^2(\mu_1,\mu_2)
 =\inf\left\{\E\norm{U_1-U_2}^2:\ \law(U_i)=\mu_i,\ i=1,2\right\},
\]
where the infimum runs over all couplings of $\mu_1$ and $\mu_2$.
In error bounds, $C>0$ and $p\ge0$ may vary between inequalities,
and $C_d$ denotes a positive constant depending only on $d$.

All probability statements about the fitted sampler refer to the
training draws in Assumption~\ref{ass:sampling}. The output law is
conditional on the fitted map and uses an independent Gaussian draw.

\begin{assumption}[Independent training draws]\label{ass:sampling}
For each fit, fix a destination $r$ and an initial sampling time
$t_+$, with $0<r<t_+\le1$ or $(r,t_+)=(0,1)$. Draw
\[
 (X_i,G_i,t_i)\stackrel{\mathrm{i.i.d.}}{\sim}
 \mu\otimes\mathcal N(0,I_d)\otimes\left(p_{r,t_+}(t)\,\dd t\right),
 \qquad 1\le i\le n,
\]
where the time density is
\begin{equation}
 p_{r,t_+}(t)=
 \begin{cases}
  \dfrac{2t}{t_+^2-r^2}\,\mathbf 1_{[r,t_+]}(t),& r>0,\\[5pt]
  \mathbf 1_{[0,1]}(t),& (r,t_+)=(0,1).
 \end{cases}
 \label{eq:time-law}
\end{equation}
For $r>0$, this is equivalent to drawing $t_i^2$ uniformly on
$[r^2,t_+^2]$. Few-step sampling may reuse the data $X_1,\ldots,X_n$
across fits. The Gaussian used for generation is independent of
all training draws.
\end{assumption}

\begin{assumption}[Bounded support]\label{ass:bounded}
There is an $M<\infty$ such that
$\mu(B_M)=1$, where $B_M=\{x\in\R^d:\norm{x}\le M\}$.
\end{assumption}

\begin{assumption}[Full-interval regularity]\label{ass:full}
The instantaneous velocity $v$ in \eqref{eq:interpolation} admits a
$C^2$ extension to $\R^d\times(-\epsilon,1+\epsilon)$ for some
$\epsilon>0$. There are constants $L_v,K_v,p_v\ge0$ such that
throughout this domain,
\[
 \norm{D_zv(z,t)}\le L_v,\qquad
 \max_{0\le j\le2}\norm{D^jv(z,t)}\le K_v(1+\norm{z})^{p_v}.
\]
\end{assumption}

\paragraph{Discussion of the assumptions.}
Both Theorems~\ref{thm:one} and~\ref{thm:smooth} use
Assumption~\ref{ass:sampling}, which pairs each observation with one
independent Gaussian draw and one training time. For $(r,t_+)=(0,1)$
this agrees, up to time reversal, with the training scheme of
Gao et al.~\cite[Section~2.1]{gao}.
Geng et al.~\cite[Section~4.3]{geng} sample both $r$ and $t$ to train a
single network for multiple destinations. We fix $r$ in each fit because
a small residual averaged over destinations can coexist with a positive
sampling error at a prescribed destination, as Proposition~\ref{prop:loss_trace}(ii)
shows for $r>0$. For such $r$, the change of time $s=t^{-1}-1$ in
\eqref{eq:parameterization} transforms \eqref{eq:time-law} into the
density $p_{r,t_+}(t)|\dd t/\dd s|=2t^3/(t_+^2-r^2)$ on
$[t_+^{-1}-1,r^{-1}-1]$. The factor $t^3$ cancels $t^{-3}$ in the
stop-gradient update, so the population update averages uniformly
over $s$ by Proposition~\ref{prop:update}(i)--(ii).

For early stopping, Assumption~\ref{ass:bounded} imposes the same
support condition, up to translation and scaling, as Zhou and
Liu~\cite[Assumption~1.1]{zhou} and Chakraborty et al.~\cite[Assumption~1]{chakraborty}.
It allows discrete laws and distributions supported on lower-dimensional
sets. Fukumizu et al.~\cite[Theorem~9]{fukumizu} require a Besov density
bounded above and away from zero on a cube, with additional smoothness
near its boundary. Zhou and Liu~\cite[Theorem~1.7]{zhou} assume a
Lipschitz score for their polynomial rate. For our normalized velocity
$m_s(y)=\E[X\mid G+sX=y]$, \eqref{eq:posterior} and
Assumption~\ref{ass:bounded} give
$\norm{D_y m_s(y)}\le sM^2\le (r^{-1}-1)M^2$ for $0\le s\le r^{-1}-1$.
The bound is finite for every $r>0$ and grows as $r\downarrow0$.

For a direct step to $r=0$, Assumption~\ref{ass:full} concerns the
true velocity $v$ in \eqref{eq:interpolation}. Benton et al.~\cite[Assumption~3]{benton}
impose a spatial Lipschitz bound on the estimated velocity driving the
sampling ODE. Under Gaussian-channel regularity of order two,
Gao et al.~\cite[Assumption~2 and Theorem~4.1]{gao} obtain uniform bounds
on $D_zv$ and $D_z^2v$, together with
$\norm{v(z,t)-v(z,s)}\le C(1+\norm{z})|t-s|$ for $s,t\in[0,1]$.
We allow $D_z^2v$ to grow polynomially in $z$ and require joint $C^2$
regularity in space and time across both endpoints. This gives the
first-derivative approximation bound \eqref{eq:full-comparison} for the
mean velocity all the way to $t=0$.

Assumptions~\ref{ass:bounded} and~\ref{ass:full} describe disjoint
classes of target laws. Under Assumption~\ref{ass:full},
Lemma~\ref{lem:characteristics} gives $F\push\mathcal N(0,I_d)=\mu$
for $F=\Phi_{0,1}$. Applying Gr\"onwall's inequality to \eqref{eq:fm-ode}
for $F$ and its inverse $\Phi_{1,0}$ gives
\[
 e^{-L_v}\norm{x-y}\le\norm{F(x)-F(y)}\le e^{L_v}\norm{x-y},
 \qquad x,y\in\R^d.
\]
The Gaussian law has full support and $F$ is a homeomorphism of $\R^d$
onto itself, so $\operatorname{supp}(\mu)=\R^d$. Gao et al.~\cite[Corollary~4.2]{gao}
obtain a bi-Lipschitz transport under Gaussian-channel regularity.
The linear growth of $F$ also transfers the Gaussian tail bound to
$\mu$. Lemma~\ref{lem:characteristics} quantifies the resulting
exponential moment in terms of $d,L_v$ and $K_v$ for the truncation
argument in Lemma~\ref{lem:empirical}.

\paragraph{Gaussian location mixtures.}\label{par:gaussian-mixtures}
Assumption~\ref{ass:full} holds for $X=Q+\xi$, where $Q$ has bounded
support and $\xi\sim\mathcal N(0,\Sigma)$ is independent of $Q$ with
$\Sigma$ positive definite. A constant $Q$ gives a nondegenerate
Gaussian, and a finitely supported $Q$ gives a finite Gaussian mixture
with common covariance $\Sigma$. Gao et al.~\cite[Proposition~4.6]{gao}
establish Gaussian-channel regularity for $\Sigma=\sigma^2 I_d$.
Proposition~\ref{prop:mixture-regularity} in Subsection~\ref{sec:mixtures}
verifies the joint space-time regularity in Assumption~\ref{ass:full}
for every positive definite $\Sigma$.

\paragraph{Training and output.}
For each training draw, form $Z_i=(1-t_i)X_i+t_iG_i$ and $V_i=G_i-X_i$.
For the fixed destination $r$, the empirical version of
$\mathcal L_{\rm CMF}$ in \eqref{eq:original} is
\begin{equation}
 \widehat{\mathcal L}_n(u)=\frac1n\sum_{i=1}^n
 \norm{u(Z_i,r,t_i)-\sg\left(\tau_u(Z_i,r,t_i;V_i)\right)}^2 .
 \label{eq:training-loss}
\end{equation}
Each update evaluates \eqref{eq:mf-target} at the current candidate
and differentiates only the prediction. Given a tolerance $\eta>0$,
training returns a field $\widehat u$ satisfying the criterion in
Section~\ref{sec:generalization}. The resulting sampling map is
\begin{equation}
 \widehat\Phi_{r,t_+}(z)=z-(t_+-r)\widehat u(z,r,t_+).
 \label{eq:fitted-map}
\end{equation}
For a single step the generated sample is $\widehat\Phi_{r,1}(G)$
with a fresh $G\sim\mathcal N(0,I_d)$. For several steps we compose
the fitted maps in decreasing order of physical time.

\paragraph{End-to-end error decomposition.}
Let $\mu_r=\law(Z_r)$ and
$\widehat\mu_r=\law(\widehat\Phi_{r,1}(G)\mid\widehat u)$.
Under the respective assumptions above, $\Phi_{r,1}(G)\sim\mu_r$
by the transport argument in the proof of Proposition~\ref{prop:loss_trace}(ii)
for $r>0$ and by Lemma~\ref{lem:characteristics} for $r=0$.
The triangle inequality and the coupling that uses the same fresh $G$
in \eqref{eq:meanflow-exact} and \eqref{eq:fitted-map} give
\begin{align*}
 \mathcal W_2(\widehat\mu_r,\mu)
 &\le \mathcal W_2(\widehat\mu_r,\mu_r)+\mathcal W_2(\mu_r,\mu)\\
 &\le (1-r)\left(\E_G\norm{\widehat u(G,r,1)-u_*(G,r,1)}^2\right)^{1/2}
     +\mathcal W_2(\mu_r,\mu).
\end{align*}
Here $\E_G$ holds the fitted field fixed. The oracle inequality
\eqref{eq:oracle} separates the bound on the squared velocity error
into approximation, generalization, and optimization terms.
Section~\ref{sec:approximation} constructs a spline that approximates
both the exact field and its first derivatives.
Section~\ref{sec:generalization} bounds the generalization error through
the deviation of the empirical stop-gradient update from its population
counterpart and measures optimization error by the empirical gap.
Section~\ref{sec:sampling} derives one-step and few-step guarantees
and bounds the stopping bias $\mathcal W_2(\mu_r,\mu)$, which
vanishes at $r=0$.

\section{Approximation}\label{sec:approximation}

For a positive destination $r$, it is convenient to work in
normalized time. Set $\ell=t_+^{-1}-1$, $B=r^{-1}-1$,
$H=B-\ell$, and write $a_B=(1+B)^{-1}=r$. We parameterize
the physical mean velocity by a field $b$ via
\begin{equation}
 s=t^{-1}-1,\qquad y=z/t,\qquad
 u_b(z,a_B,t)=\frac{z-b(y,s)}{t},\qquad \ell\le s\le B .
 \label{eq:parameterization}
\end{equation}
Then $Y_s=Z_t/t=G+sX$ has law $\nu_s$ and instantaneous velocity
$m_s(y)=\E[X\mid Y_s=y]$. Write $\phi_{q,s}$ for the flow of $m$
from $s$ to $q$. The target for $b$, the sampling map, and the
derivative along this flow are
\begin{equation}
 \begin{split}
 b_*(y,s)&=\int_0^1
 m_{s+\tau(B-s)}\left(\phi_{s+\tau(B-s),s}(y)\right)\,\dd\tau,\\
 T_b(y,s)&=y+(B-s)b(y,s),\qquad
 \mathcal D b=\partial_s b+D_y b\,m_s.
 \end{split}
 \label{eq:target}
\end{equation}
Indeed, integrating the flow equation gives
$T_{b_*}(y,s)=\phi_{B,s}(y)$. For the direct step to $r=0$ we
work in physical coordinates $(z,t)$ and approximate $u_*(z,0,t)$
from \eqref{eq:meanflow-exact}.

In flow matching, Zhou and Liu~\cite[Theorem~3.1]{zhou} approximate
the instantaneous velocity with ReLU networks. Ruthotto and
Treister~\cite[Section~4.1]{ruthotto} fit the instantaneous velocity
at each time by regularized least squares over spatial tensor-product
cubic B-splines. For one-step generation, Yakovlev~\cite[Definitions~3.4
and~3.5]{yakovlev} uses cubic B-spline quasi-interpolation in time
to construct a class of average velocities from neural networks.

The conditional MeanFlow model target in \eqref{eq:mf-target} involves
$\partial_t u+D_z u\,V$, and the approximation error in
\eqref{eq:approxnorm} includes a derivative along the flow.
We use quadratic B-splines in both space and time. They are $C^1$
across knots, and linear constraints on their coefficients suffice
to bound the field and its first derivatives uniformly.
B-spline expansions have been used both to design neural networks
and to establish their approximation rates~\cite{suzuki,duan,fakhoury,belomestny,fukumizu,yakovlev}.
Every spline in our class can be represented exactly by a neural
network with fixed hidden layers and a trainable linear output layer.

\paragraph{Spline class.} We use the centered quadratic cardinal B-spline
\[
 \beta(x)=\frac12\left[(x+3/2)_+^2-3(x+1/2)_+^2
                 +3(x-1/2)_+^2-(x-3/2)_+^2\right].
\]
For $v=(y,s)\in\R^{d+1}$ and mesh $0<h\le1$, let
\begin{equation}
 B_j(v)=\prod_{\alpha=1}^{d+1}\beta(v_\alpha/h-j_\alpha),
 \qquad b(v)=\sum_{j\in\mathbb Z^{d+1}}c_j B_j(v).
 \label{eq:spline}
\end{equation}
For a bounded closed box $\mathcal B\subset\R^{d+1}$ and nonnegative
bounds $K_0,K_x,K_t$, let $\mathcal C=\mathcal C(h,\mathcal B,K_0,K_x,K_t)$
consist of the splines in \eqref{eq:spline} with $c_j=0$ for
$hj\notin\mathcal B$ and
\begin{equation}
 \norm{c_j}_\infty\le K_0,\qquad
 \left\|\frac{c_{j+e_\alpha}-c_j}{h}\right\|_\infty
 \le
 \begin{cases}
 K_x,&1\le\alpha\le d,\\
 K_t,&\alpha=d+1
 \end{cases}
 \qquad (j\in\mathbb Z^{d+1}).
 \label{eq:spline-class}
\end{equation}
Here $e_\alpha$ is the $\alpha$th coordinate vector. The difference
bounds include pairs of knots across the boundary of $\mathcal B$.
By \eqref{eq:spline-difference}, $\partial_\alpha b(v)$ is a convex
combination of the quotients $(c_{j+e_\alpha}-c_j)/h$.

\paragraph{Network representation.}
Let $J_h:=\left\{j\in\mathbb Z^{d+1}:hj\in\mathcal B\right\}$ and $N_h=|J_h|$.
Fix an ordering of $J_h$ and define the feature vector and output
weight matrix by
\[
 \Phi_h(v)=\bigl(B_j(v)\bigr)_{j\in J_h}\in\R^{N_h},
 \qquad \mathbf W=[c_j]_{j\in J_h}\in\R^{d\times N_h}.
\]
Let $\mathcal W_h$ consist of the matrices satisfying
\eqref{eq:spline-class} with $c_j=0$ for $j\notin J_h$.
Only finitely many of these linear inequalities are nontrivial,
and the coefficient bounds make $\mathcal W_h$ a compact convex
polytope containing zero. By \eqref{eq:spline},
\begin{equation}
 b_{\mathbf W}(v)=\mathbf W\Phi_h(v),\qquad
 \mathcal C=\{b_{\mathbf W}:\mathbf W\in\mathcal W_h\}.
 \label{eq:network-representation}
\end{equation}
The hidden layers compute the fixed features $\Phi_h$, and only
the $J=dN_h$ entries of the linear output layer $\mathbf W$ are
trained. A related architecture, \mbox{ExSpliNet}, uses linear
combinations of tensor-product B-splines in its outer layer and
allows the inner map to be the identity
\cite[Sections~5.1 and~5.2]{fakhoury}.

Following Duan et al.~\cite[Lemma~3.2]{duan}, we compute each $B_j$
exactly with a network of rectified quadratic units (ReQU).
Indeed, $\beta$ is a linear combination of four translates of
the activation $\sigma(x)=(x)_+^2$, and the products in
\eqref{eq:spline} can be formed recursively using
$4xy=(x+y)^2-(x-y)^2$ and $x^2=\sigma(x)+\sigma(-x)$.
Belomestny et al.~\cite[proof of Theorem~2, Step~2]{belomestny}
use this product construction to approximate smooth functions and
their derivatives simultaneously.

\begin{samepage}
The next lemma gives derivative bounds in terms of the output weights
and approximation rates for $c_j=f(hj)$. We prove it in Subsection~\ref{sec:splines}.

\begin{lemma}[Spline stability and quasi-interpolation]
Let $0<h\le1$ and let $B_j$ be as in \eqref{eq:spline}.\label{lem:spline}
\begin{enumerate}
\renewcommand{\labelenumi}{(\roman{enumi})}
\item \textup{Affine reproduction.} For every $v\in\R^{d+1}$,
\[
 B_j(v)\ge0\quad(j\in\mathbb Z^{d+1}),\qquad
 \sum_{j\in\mathbb Z^{d+1}}B_j(v)=1,\qquad
 \sum_{j\in\mathbb Z^{d+1}}hj B_j(v)=v.
\]
\item \textup{Uniform bounds.} For every $b\in\mathcal C$ in
\eqref{eq:spline-class} and $v=(y,s)\in\R^{d+1}$,
\[
 \norm{b(v)}_\infty\le K_0,\qquad
 \max_{1\le\alpha\le d}\norm{\partial_{y_\alpha}b(v)}_\infty\le K_x,\qquad
 \norm{\partial_s b(v)}_\infty\le K_t .
\]
\item \textup{Stability.} Let $b,b'$ have coefficients $c_j,c'_j$
in \eqref{eq:spline}. If $\rho=\sup_{j\in\mathbb Z^{d+1}}\norm{c_j-c'_j}_\infty<\infty$, then
\[
 \norm{b-b'}_\infty\le C_d\rho,\qquad
 \norm{Db-Db'}_\infty\le C_d\rho/h .
\]
\item \textup{Quasi-interpolation.} Let $f\in C_c^2(\R^{d+1};\R^d)$
with $\operatorname{supp} f\subseteq\mathcal B$. If
$\norm{\partial_\alpha\partial_\gamma f}_\infty\le D_2$ for all
$1\le\alpha,\gamma\le d+1$, then $b_f(v)=\sum_{j\in J_h}f(hj)B_j(v)$ satisfies
\begin{equation}
 \norm{b_f-f}_\infty\le C_d D_2 h^2,\qquad
 \norm{D b_f-D f}_\infty\le C_d D_2 h .
 \label{eq:splineapprox}
\end{equation}
\end{enumerate}
\end{lemma}
\end{samepage}

By Lemma~\ref{lem:spline}(ii), linear constraints on the output weights
control the spline's derivatives even at points never visited during
training. Part~(iv) explains how the derivative along the flow in
\eqref{eq:approxnorm} affects the choice of mesh. Squaring the estimates
in \eqref{eq:splineapprox} gives a factor of $h^4$ for the field values
and $h^2$ for the first derivatives.

We apply the lemma to a smooth cutoff of $b_*$ on the normalized
interval $[\ell,B]$. Take
\begin{equation}
 \begin{aligned}
  h&=\left\lceil n^{1/(d+3)}\right\rceil^{-1},\qquad R=BM+\sqrt{32\log(2n)},\\
  \mathcal B&=[-R-1,R+1]^d\times[\ell-1,B+1],\qquad K_0=M+1,\\
  K_x&=C e^{C(1+B)^2},\qquad K_t=C e^{C(1+B)^2}(1+B+R)^p .
 \end{aligned}
 \label{eq:interval-class}
\end{equation}
Here $C,p$ depend only on $d,M$. The choice of $R$ controls the
Gaussian tail of $Y_s$. For fixed $B$ and confidence level, the mesh
balances $h^2$ in \eqref{eq:approxrate} against the statistical term
of order $h^{-(d+1)}/n$ up to logarithmic factors in \eqref{eq:oracle}.

\section{Generalization}\label{sec:generalization}

\paragraph{Empirical gap.}
Let $g\in\mathcal C$ denote the trainable spline. For $r>0$ use
\eqref{eq:parameterization} with $b=g$, and for $r=0$ set
$u_g(z,0,t)=g(z,t)$. For a spline direction $f$,
define the normalized stop-gradient update by
\begin{equation}
 \begin{aligned}
 S_n(g)[f]&=\frac{1}{\lambda_{r,t_+}}
    \left.\frac{\dd}{\dd\varepsilon}
       \widehat{\mathcal L}_n(u_{g+\varepsilon f})\right|_{\varepsilon=0},
 &
 \lambda_{r,t_+}&=
 \begin{cases}
   4rH/(t_+^2-r^2), & r>0,\\
   2, & (r,t_+)=(0,1).
 \end{cases}
 \end{aligned}
 \label{eq:normalized-update}
\end{equation}
In this derivative all targets in \eqref{eq:training-loss} are held
fixed at $u_g$. The positive factor $\lambda_{r,t_+}$ is common to
all draws. Equations~\eqref{eq:scores} and \eqref{eq:fullfield}
give explicit formulas for $S_n$. The empirical gap is
\begin{equation}
 \gap_n(g)=\sup_{g'\in\mathcal C} S_n(g)[g-g'] .
 \label{eq:vi}
\end{equation}
The gap is nonnegative since $g'=g$ is feasible. It vanishes
exactly when $S_n(g)[g'-g]\ge0$ for every $g'\in\mathcal C$.

For either choice of time coordinates, write $g_{\mathbf W}(v)=
\mathbf W\Phi_h(v)$ as in \eqref{eq:network-representation}.
For $\mathbf W,\mathbf W'\in\mathcal W_h$, linearity gives
\[
 D_{\mathbf W}g_{\mathbf W}(v)[\mathbf W-\mathbf W']
 =(\mathbf W-\mathbf W')\Phi_h(v)
 =g_{\mathbf W}(v)-g_{\mathbf W'}(v).
\]
Let $\ip{A}{B}_F=\operatorname{tr}(A^\top B)$ denote the Frobenius
inner product. With the targets in \eqref{eq:training-loss} fixed
at $u_{g_{\mathbf W}}$, the chain rule and \eqref{eq:normalized-update}
give
\[
 S_n(g_{\mathbf W})[g_{\mathbf W}-g_{\mathbf W'}]
 =\frac{1}{\lambda_{r,t_+}}
 \ip{\nabla_{\mathbf W}\widehat{\mathcal L}_n(u_{g_{\mathbf W}})}
    {\mathbf W-\mathbf W'}_F .
\]
By \eqref{eq:network-representation}, the supremum over $g'\in\mathcal C$
in \eqref{eq:vi} is a maximum over $\mathbf W'\in\mathcal W_h$. Hence
\begin{equation}
 \gap_n(g_{\mathbf W})
 =\frac{1}{\lambda_{r,t_+}}
 \max_{\mathbf W'\in\mathcal W_h}
 \ip{\nabla_{\mathbf W}\widehat{\mathcal L}_n(u_{g_{\mathbf W}})}
    {\mathbf W-\mathbf W'}_F .
 \label{eq:weight-gap}
\end{equation}
Thus $\lambda_{r,t_+}\gap_n(g_{\mathbf W})$ is the Frank--Wolfe
gap \cite[Eq.~(2)]{jaggi} for the loss with the current targets
held fixed. We can compute \eqref{eq:weight-gap} by solving a single
linear program over the output weights.
For a network with trainable hidden layers, the parameter derivative
$D_\theta g_\theta[\theta-\theta']$ generally differs from
$g_\theta-g_{\theta'}$, the direction needed in the proof of
Proposition~\ref{prop:oracle}.

We take $\widehat u=u_{\widehat g}$ for any measurable choice of
$\widehat g\in\mathcal C$ with $\gap_n(\widehat g)\le\eta$.
Proposition~\ref{prop:update} establishes the existence of such a fit.

\paragraph{Error on one interval.}
For $0\le\ell<B$, the following norms measure the error at the
initial sampling time and its average over the interval,
\[
 \norm{f}_\ell^2=\E\left[\norm{f(Y_\ell,\ell)}^2\right],\qquad
 \norm{f}_U^2=\frac1H\int_\ell^B \E\norm{f(Y_s,s)}^2\,\dd s .
\]
For $B\ge0$ define
\begin{equation}
 \mathcal E_n(B,\delta,\eta):=
 C\sqrt{\eta}
 + C e^{C(1+B)^2}(1+\log n)^p
   \left(n^{-1/(d+3)}+\sqrt{\frac{\log(1/\delta)}n}\right),
 \label{eq:rate}
\end{equation}
with constants depending only on $d,M$.
The next proposition controls both errors using the same training
sample. Its proof in Subsection~\ref{sec:splines} combines the spline
approximation with the oracle inequality of Subsection~\ref{sec:oracle}.

\begin{proposition}[Uniform finite-sample rate on one interval]\label{prop:interval}
Suppose Assumptions~\ref{ass:sampling} and~\ref{ass:bounded} hold.
Fix $0\le\ell<B$, $n\ge2$, $\eta>0$, and $\delta\in(0,1)$.
Take $r=(1+B)^{-1}$ and $t_+=(1+\ell)^{-1}$ in \eqref{eq:time-law}.
For suitable $C,p$ in \eqref{eq:interval-class}, with probability
at least $1-\delta$, every $\widehat b\in\mathcal C$ with
$\gap_n(\widehat b)\le\eta$ satisfies
\begin{equation}
 \left(\norm{\widehat b-b_*}_\ell^2+
       \norm{\widehat b-b_*}_U^2\right)^{1/2}
 \le\mathcal E_n(B,\delta,\eta),
 \label{eq:interval}
\end{equation}
where $\mathcal E_n(B,\delta,\eta)$ is defined in \eqref{eq:rate}.
For fixed $B$, the right-hand side is independent of $\ell$.
Every member of the class also satisfies
\begin{equation}
 \Lip_y(\widehat b)\le C_d K_x,
 \label{eq:interval-lip}
\end{equation}
where $\Lip_y$ is the spatial Lipschitz seminorm taken
uniformly in $s\in\R$.
\end{proposition}

The sampler evaluates $\widehat b$ at $s=\ell$, a time that has
probability zero under the training law \eqref{eq:time-law}.
The boundary term in \eqref{eq:energy} controls the error there at
the same rate as the error averaged over time. In particular, combining
\eqref{eq:interval} with \eqref{eq:maps} gives
\[
 \mathcal W_2\left((T_{\widehat b}(\cdot,\ell))\push\nu_\ell,\nu_B\right)
 \le (B-\ell)\norm{\widehat b-b_*}_\ell
 \le (B-\ell)\mathcal E_n(B,\delta,\eta).
\]
For fixed $B$, the map error bound is thus proportional to the interval length.

\section{Sampling}\label{sec:sampling}

For a single step to $a\in(0,1)$, let $A:=a^{-1}-1$ and use
$[\ell,B]=[0,A]$ in \eqref{eq:interval-class}. The training time
has density $2t/(1-a^2)$ on $[a,1]$ by \eqref{eq:time-law}.
Substituting \eqref{eq:parameterization} into \eqref{eq:fitted-map}
gives
\[
 \widehat Z_a=\widehat\Phi_{a,1}(G)
 =aG+(1-a)\widehat b(G,0)=a\left\{G+A\widehat b(G,0)\right\}.
\]
The one-step bound separates the error from estimating the map to
time $a$ from the bias of stopping there. The first error is controlled
by \eqref{eq:rate}, and the second is controlled by the original
interpolant coupling.

\begin{theorem}[A single MeanFlow model evaluation]\label{thm:one}
Suppose Assumptions~\ref{ass:sampling} and~\ref{ass:bounded} hold.
For every $n\ge2$, $a\in(0,1)$, $\eta>0$, and $\delta\in(0,1)$, there
is a measurable fit $\widehat b$ with $\gap_n(\widehat b)\le\eta$.
With probability at least $1-\delta$, every such fit satisfies
\begin{equation}
 \mathcal{W}_2\left(\law(\widehat Z_a\mid\widehat b),\mu\right)
 \le a\sqrt{d+\E[\norm{X}^2]}+(1-a)\mathcal E_n(A,\delta,\eta).
 \label{eq:main}
\end{equation}
The second term alone bounds the error to $\law(Z_a)$,
where $\mathcal E_n(A,\delta,\eta)$ is defined in \eqref{eq:rate}.
\end{theorem}

For fixed $a$ and $\delta$, an empirical gap of at most $n^{-2/(d+3)}$
suffices for one network evaluation to approximate $\law(Z_a)$ in
$\mathcal W_2$ at rate $n^{-1/(d+3)}$ up to logarithmic factors.
As $a\downarrow0$, the bias bound in \eqref{eq:main} decays linearly
in $a$, while the statistical prefactor in \eqref{eq:rate} grows as
$e^{C/a^2}$.

A finite partition of the normalized time interval gives a few-step
sampler. The next bound weights the error of each interval by the
Lipschitz constants of the learned maps applied after it.

\begin{corollary}[Few-step sampling]\label{cor:few}
Suppose Assumptions~\ref{ass:sampling} and~\ref{ass:bounded} hold.
Let $0=s_0<s_1<\cdots<s_k=A$ and $\Delta_i=s_i-s_{i-1}$. On
$[s_{i-1},s_i]$, fit $\widehat b_i$ with gap at most $\eta_i>0$
in the class specified by \eqref{eq:interval-class} for
$[\ell,B]=[s_{i-1},s_i]$. One may use the same data $X_1,\ldots,X_n$
with independent time and Gaussian draws for each interval.
Start at $G$ and apply $y\mapsto y+\Delta_i\widehat b_i(y,s_{i-1})$
in order. Let $\widehat\mu_{a,k}$ be the law after scaling the
last state by $a$. With probability at least $1-\delta$,
\begin{equation}
 \mathcal{W}_2(\widehat\mu_{a,k},\mu)
 \le a\sqrt{d+\E[\norm{X}^2]}
 +a\sum_{i=1}^k \Delta_i\,\mathcal E_n(s_i,\delta/k,\eta_i)
     \prod_{j=i+1}^k(1+\Delta_j L_j),\quad
 L_j=C e^{C(1+s_j)^2},
 \label{eq:few}
\end{equation}
where $\mathcal E_n(s_i,\delta/k,\eta_i)$ is defined in \eqref{eq:rate}.
The constants depend only on $d,M$. Each map uses one MeanFlow model evaluation.
\end{corollary}

In \eqref{eq:few}, the last map contributes its local error with
weight $a\Delta_k$, whereas errors from earlier maps can be amplified
by every subsequent step. For fixed $a$, $k$, and $\delta$, the
weights are bounded independently of $n$. The statistical term thus
retains the one-step exponent $1/(d+3)$ even when all fits reuse
the same $n$ data points.

We next choose $a$ as a function of $n$ so that the accumulated
estimation and optimization terms in \eqref{eq:few} decay faster
than the stopping bias bound.

\begin{corollary}[Consistency for bounded-support targets]\label{cor:log}
Suppose Assumptions~\ref{ass:sampling} and~\ref{ass:bounded} hold.
For a fixed $k\ge1$, take $A=c_{d,M,k}\sqrt{\log n}$ with
$c_{d,M,k}>0$ sufficiently small, $a=(1+A)^{-1}$,
$\max_{1\le i\le k}\eta_i\le n^{-2/(d+3)}$ and $\delta=n^{-2}$.
Then
\[
 \mathcal{W}_2(\widehat\mu_{a,k},\mu)=\mathcal O_{d,M,k}\left((\log n)^{-1/2}\right)
 \quad\text{with probability at least }1-n^{-2}.
\]
\end{corollary}

Corollary~\ref{cor:log} gives consistency with a fixed number of
network evaluations, including $k=1$, even for discrete targets or
targets supported on a lower-dimensional set. The logarithmic rate
in this bound comes from the choice $a=\left(1+c_{d,M,k}\sqrt{\log n}\right)^{-1}$.
With $c_{d,M,k}$ sufficiently small, the accumulated error of the
learned maps in \eqref{eq:few} is $o\left((\log n)^{-1/2}\right)$.

If the instantaneous velocity is regular through the data endpoint,
we can train at destination $r=0$ in physical time. The following theorem
then controls a single Gaussian-to-data step without a stopping bias.

\begin{theorem}[A direct step to time zero]\label{thm:smooth}
Suppose Assumptions~\ref{ass:sampling} and~\ref{ass:full} hold.
There exist $c_0,C_0,p_0>0$ such that the following holds for
every $n\ge2$, $\delta\in(0,1)$, and $\eta>0$. Take $r=0$
and uniform $t_i\in[0,1]$ in \eqref{eq:training-loss}. Use the class
\eqref{eq:spline-class} in $(z,t)$ with $h=\lceil n^{1/(d+3)}\rceil^{-1}$,
$R=c_0\sqrt{\log(2n/\delta)}$ and
\[
 \mathcal B=[-R-1,R+1]^d\times[-\epsilon/2,1+\epsilon/2],
 \qquad K_0=K_x=K_t=C_0(1+R)^{p_0}.
\]
There exists a measurable fit with empirical gap at most $\eta$. With probability at least
$1-\delta$, every such fit $\widehat u$ satisfies
\begin{equation}
 \mathcal{W}_2\left(\law(G-\widehat u(G,0,1)\mid\widehat u),\mu\right)
 \le C\sqrt{\eta}
  +C\left(1+\log(2n/\delta)\right)^p
       \left(n^{-1/(d+3)}+\sqrt{\frac{\log(2/\delta)}n}\right).
 \label{eq:smooth}
\end{equation}
The constants depend only on $d,\epsilon,L_v,K_v$ and $p_v$.
\end{theorem}

Under Assumption~\ref{ass:full}, the derivative bounds for the spline
approximation in \eqref{eq:full-comparison} hold all the way to $t=0$
and grow only polynomially in $R$. Since $R$ grows as
$\sqrt{\log(2n/\delta)}$, these bounds cost only logarithmic factors.
For fixed $\delta$ and $\eta\le n^{-2/(d+3)}$, a single evaluation
therefore attains the same statistical exponent $1/(d+3)$ for $\mu$
as Theorem~\ref{thm:one} gives for a fixed intermediate law.

\section{Proofs}\label{sec:proofs}

\subsection{The empirical MeanFlow model equation}\label{sec:estimator}

We first justify the normalized approximation target in
\eqref{eq:target} and then derive the update in \eqref{eq:normalized-update}
from the observed training draws. Throughout this subsection,
$0\le\ell<B$, $H=B-\ell$, $a_B=(1+B)^{-1}$, and $t_+=(1+\ell)^{-1}$.
The next lemma shows that the characteristics of $m_s$ have the
same one-time marginals as $Y_s=G+sX$ and identifies the equation
satisfied by $b_*$.

\begin{lemma}[Flow transport and exact mean velocity]\label{lem:transport}
Under Assumption~\ref{ass:bounded}, the normalized field is smooth and globally spatially
Lipschitz on every bounded time interval. Its flow transports
$\nu_s$ to $\nu_q$, and $T_{b_*}(y,s)=\phi_{B,s}(y)$.
For every continuously differentiable candidate $b$, the normalized population residual is
\begin{equation}
 R_b=b-m_s-(B-s)\mathcal D b,\qquad \mathcal D T_b=-R_b,
 \qquad R_{b_*}=0.
 \label{eq:residual}
\end{equation}
\end{lemma}

\begin{proof}
Let $B_M:=\{x\in\R^d:\norm{x}\le M\}$. Conditional on $X=x$,
the density of $Y_s$ at $y$ is
$(2\pi)^{-d/2}\exp(-\norm{y-sx}^2/2)$. Bayes' rule
therefore gives the posterior
\[
 \pi_{s,y}(\dd x)
 =\frac{\exp(P_s(y,x))\,\mu(\dd x)}
        {\int_{B_M}\exp(P_s(y,x'))\,\mu(\dd x')},
 \qquad P_s(y,x)=s y\cdot x-\frac12s^2\norm{x}^2 .
\]
Here the common factor $(2\pi)^{-d/2}\exp(-\norm{y}^2/2)$
has canceled. The conditional mean and its spatial Jacobian are
\begin{equation}
 m_s(y)=
 \frac{\int_{B_M} x\,e^{P_s(y,x)}\,\mu(\dd x)}
      {\int_{B_M} e^{P_s(y,x)}\,\mu(\dd x)},\qquad
 D_y m_s(y)=s\Cov(X\mid Y_s=y).
 \label{eq:posterior}
\end{equation}
On each compact set in $(y,s)$, the integrands and their
derivatives are uniformly bounded for $x\in B_M$. The denominator
is strictly positive, so differentiation under the integrals
gives smoothness. In particular,
\[
 \partial_{y_j}m_s^i(y)
 =s\left(\int_{B_M} x_i x_j\,\pi_{s,y}(\dd x)
             -m_s^i(y)m_s^j(y)\right).
\]
For any $u\in\R^d$ with $\norm{u}=1$, the posterior variance
has the bound
\begin{align*}
 u^\top\Cov(X\mid Y_s=y)u
 &=\operatorname{Var}_{\pi_{s,y}}(u\cdot X)\\
 &=\int_{B_M}(u\cdot x)^2\,\pi_{s,y}(\dd x)
        -\left(\int_{B_M}u\cdot x\,\pi_{s,y}(\dd x)\right)^2\\
 &\le \int_{B_M}(u\cdot x)^2\,\pi_{s,y}(\dd x)
 \le \int_{B_M}\norm{x}^2\,\pi_{s,y}(\dd x)
 \le M^2 .
\end{align*}
It follows that 
\[
\norm{D_y m_s}\le M^2|s|.
\]
The posterior mean also satisfies $\norm{m_s}\le M$, so the
ODE has a unique global flow on any bounded time interval and
\[
\norm{\phi_{q,s}(y)-y}\le M|q-s|.
\]

To prove transport, fix $q$ and $f\in C_c^1(\R^d)$ and set
$\psi(s,y)=f(\phi_{q,s}(y))$. The composition identity
$\psi(s+h,\phi_{s+h,s}(y))=\psi(s,y)$ gives
$\partial_s\psi+D_y\psi\,m_s=0$ upon differentiation at $h=0$.
The displacement bound implies that the spatial supports of
$\psi(s,\cdot)$ lie in a common compact set for $s$ in a bounded
interval. Its first derivatives are bounded there, and $X$ is
bounded. Hence, along $Y_s=G+sX$,
\begin{align*}
 \frac{\dd}{\dd s}\E\left[\psi(s,Y_s)\right]
 &=\E\left[\partial_s\psi(s,Y_s)+D_y\psi(s,Y_s)X\right]\\
 &=\E\left[\partial_s\psi(s,Y_s)+D_y\psi(s,Y_s)m_s(Y_s)\right]=0 .
\end{align*}
Evaluating the constant expectation at $s$ and at $q$ gives
the following identity, with both state integrals over $\R^d$.
\[
\int_{\R^d} f(\phi_{q,s}(y))\,\nu_s(\dd y)=\int_{\R^d} f(y)\,\nu_q(\dd y).
\]
Since these test functions determine probability laws,
$(\phi_{q,s})\push\nu_s=\nu_q$.

Finally, integrating the ODE from $s$ to $B$ yields
\[
 \phi_{B,s}(y)-y=\int_s^B m_q(\phi_{q,s}(y))\,\dd q
                =(B-s)b_*(y,s),
\]
where the second equality uses $q=s+\tau(B-s)$ for $s<B$
and holds by continuity at $s=B$. For any candidate $b$,
\[
\mathcal D T_b=m_s-b+(B-s)\mathcal D b=-R_b.
\]
For $b=b_*$,
the map $T_{b_*}=\phi_{B,s}$ is constant along the
characteristic, which gives $\mathcal D T_{b_*}=0$ and proves
\eqref{eq:residual}.
\end{proof}

For $r=a_B$, draw $t_i$ according to \eqref{eq:time-law} and set
$s_i=t_i^{-1}-1$, $y_i=G_i+s_iX_i$. For a generic draw, let
$t=(1+s)^{-1}$ and define
\begin{equation}
 w(s)=\frac{t_+^2-a_B^2}{2Ht^3},\qquad
 R_b^X=b-X-(B-s)(\partial_s b+D_yb\,X).
 \label{eq:weights}
\end{equation}
The explicit form of \eqref{eq:normalized-update} and its
population counterpart are
\begin{equation}
 S_n(b)[f]=\frac1n\sum_{i=1}^n w(s_i)
          \ip{f(y_i,s_i)}{R_b^{X_i}(y_i,s_i)},\qquad
 S(b)[f]=\E_U\left[\ip{f(Y_s,s)}{R_b(Y_s,s)}\right],
 \label{eq:scores}
\end{equation}
where $\E_U$ denotes the uniform-time law $s\sim
\operatorname{Unif}[\ell,B]$, $Y_s\sim\nu_s$.

The time weights in \eqref{eq:weights} convert the sampled time law to
the uniform law used in \eqref{eq:scores}. The following result relates
the weighted field to the original stop-gradient update and establishes
existence of a fit with a prescribed gap tolerance.

\begin{proposition}[Conditional update and empirical gap]\label{prop:update}
Suppose Assumptions~\ref{ass:sampling} and~\ref{ass:bounded} hold.
Let $\mathcal C$ be the spline class in \eqref{eq:spline-class}
and use the gap in \eqref{eq:vi}.
\begin{enumerate}
\renewcommand{\labelenumi}{(\roman{enumi})}
\item For fixed $b$ in $\mathcal C$ and a deterministic spline direction $f$, the empirical field in \eqref{eq:scores} has
expectation $S(b)[f]$. The time weights satisfy
$1\le W:=\sup_{s\in[\ell,B]} w(s)\le(1+B)^2$.

\item For each draw and spline direction $f$, the stop-gradient
directional derivative of the corresponding summand in
\eqref{eq:training-loss} under $b\mapsto b+\varepsilon f$ is
$\lambda_{a_B,t_+}$ times the corresponding weighted pairing
in \eqref{eq:scores}. Thus \eqref{eq:scores} agrees with
\eqref{eq:normalized-update}.

\item There is a zero-gap point for every training sample. The
gap at a candidate is computable by linear programming, and for
every $\eta>0$ there is a measurable fit $\widehat b$ satisfying
$\gap_n(\widehat b)\le\eta$. These existence and certification
statements also hold for the full-interval field in
\eqref{eq:fullfield} on the class \eqref{eq:spline-class} in $(z,t)$
under Assumptions~\ref{ass:sampling} and~\ref{ass:full}.
\end{enumerate}
\end{proposition}

\begin{proof}
We divide the proof into several steps.

\smallskip\noindent
\textbf{Step 1. Time weights and unbiasedness.}
With $t(s)=(1+s)^{-1}$, the density of $s$ is
\[
p_s(s)=2(t(s))^3/(t_+^2-a_B^2)
\qquad\text{on $[\ell,B]$},
\]
because
$|\dd t/\dd s|=(t(s))^2$. In particular $p_s(s)w(s)=1/H$, so
$\E[w(s)]=1$ and $W\ge1$. Using $H=1/a_B-1/t_+$,
\[
 W=\frac{t_+^2-a_B^2}{2H a_B^3}
   =\frac{t_+(t_++a_B)}{2a_B^2}
   \le a_B^{-2}=(1+B)^2.
\]
Fix $b$ and $f$. Conditional expectation at a fixed $s$ gives
\[
\E\left[R_b^X(Y_s,s)\mid Y_s\right]=R_b(Y_s,s),
\]
since the residual in
\eqref{eq:weights} is affine in $X$. It follows that
\begin{align*}
 \E S_n(b)[f]
 &=\int_\ell^B p_s(s)w(s)
   \E\left[\ip{f(Y_s,s)}{R_b^X(Y_s,s)}\right]\,\dd s\\
 &=\frac1H\int_\ell^B\int_{\R^d}
   \ip{f(y,s)}{R_b(y,s)}\,\nu_s(\dd y)\,\dd s=S(b)[f].
\end{align*}

\smallskip\noindent
\textbf{Step 2. Relation to the stop-gradient update.}
Along $Z_t$, we have $y=G+sX$, $\dd y/\dd t=-X/t^2$,
$\dd s/\dd t=-1/t^2$, and $u_b-V=(X-b)/t$. The chain rule gives
\[
 \frac{\dd}{\dd t}u_b(Z_t,a_B,t)
 =\frac{b-X}{t^2}+\frac{\partial_s b+D_y b\,X}{t^3}.
\]
Using $(t-a_B)/(a_Bt)=B-s$, we obtain
\[
 u_b+(t-a_B)\frac{\dd}{\dd t}u_b-V
 =-\frac{a_B}{t^2}\left[b-X-(B-s)(\partial_s b+D_yb\,X)\right]
 =-\frac{a_B}{t^2}R_b^X .
\]
At the unperturbed $b$, the target in \eqref{eq:mf-target} is
\begin{equation}
 \begin{aligned}
  \tau_b&:=\tau_{u_b}(Z_t,a_B,t;V)
    \\
    &=V-(t-a_B)\frac{\dd}{\dd t}u_b(Z_t,a_B,t)\\
   &=V-(t-a_B)\left[
       \frac{b(y,s)-X}{t^2}
      +\frac{\partial_s b(y,s)+D_y b(y,s)X}{t^3}\right].
 \end{aligned}
 \label{eq:frozen-target}
\end{equation}
Perturbing $b$ to $b+\varepsilon f$ changes the prediction by
$-\varepsilon f(y,s)/t$. With \eqref{eq:frozen-target} held fixed,
the derivative for one draw is
\begin{align*}
 \left.\frac{\dd}{\dd\varepsilon}
   \norm{u_b(Z_t,a_B,t)-\varepsilon f(y,s)/t-\tau_b}^2
 \right|_{\varepsilon=0}
 &=-\frac{2}{t}\ip{f(y,s)}{u_b(Z_t,a_B,t)-\tau_b}\\
 &=\frac{2a_B}{t^3}\ip{f(y,s)}{R_b^X(y,s)}\\
 &=\frac{4a_BH}{t_+^2-a_B^2}\,
         w(s)\ip{f(y,s)}{R_b^X(y,s)} .
\end{align*}
The last equality follows from \eqref{eq:weights}.
Substituting $z=ty$ into the finite-time
update also gives
\begin{equation}
 z-(t-a_B)u_b(z,a_B,t)
 =a_B y+\frac{t-a_B}{t}b(y,s)
 =a_B\left(y+(B-s)b(y,s)\right).
 \label{eq:physical-step}
\end{equation}

\smallskip\noindent
\textbf{Step 3. Existence of a zero-gap point.}
Stack the columns of $\mathbf W$ in \eqref{eq:network-representation}
into $\theta\in\R^J$, where $J=dN_h$, and let $C$ be the image of
$\mathcal W_h$ under this operation.
Let $\varphi_j:\R^{d+1}\to\R^d$ be the vector-valued basis
function for coefficient $j$, that is, its scalar knot basis
function in the associated output coordinate and zero in the
others. Then $b_\theta=\sum_{j=1}^J\theta_j\varphi_j$ for
$\theta\in C$. For each data triple, let
$\Psi_i,A_i\in\R^{d\times J}$ have $j$th columns
\begin{align*}
 (\Psi_i)_{\cdot j}&=\varphi_j(y_i,s_i),\\
 (A_i)_{\cdot j}&=\varphi_j(y_i,s_i)
 -(B-s_i)\left(\partial_s\varphi_j+D_y\varphi_j\,X_i\right)(y_i,s_i).
\end{align*}
Thus $b_\zeta(y_i,s_i)=\Psi_i\zeta$ for any direction
$\zeta\in\R^J$ and
$R_{b_\theta}^{X_i}(y_i,s_i)=A_i\theta-X_i$. Writing
$w_i=w(s_i)$ and using \eqref{eq:scores}, we obtain
\begin{align*}
 S_n(b_\theta)[b_\zeta]
 &=\frac1n\sum_{i=1}^n w_i\ip{\Psi_i\zeta}{A_i\theta-X_i}
   =\ip{g_n(\theta)}{\zeta},\\
 g_n(\theta)&=M_n\theta-q_n,\qquad
 M_n=\frac1n\sum_{i=1}^n w_i\Psi_i^\top A_i,\qquad
 q_n=\frac1n\sum_{i=1}^n w_i\Psi_i^\top X_i .
\end{align*}
In particular, $g_n$ is affine in $\theta$ and measurable in
the training sample.

Let $\Pi_C(x)=\arg\min_{\theta'\in C}\norm{x-\theta'}^2$.
Euclidean projection onto a nonempty closed convex set is
single-valued and nonexpansive. Hence
$F_n(\theta)=\Pi_C(\theta-g_n(\theta))$ is a continuous
self-map of $C$. We use the finite-dimensional form of
Brouwer's fixed-point theorem, which states that if $C\subset\R^J$ is nonempty,
compact, and convex and $F:C\to C$ is continuous, then some
$\theta_*\in C$ satisfies $F(\theta_*)=\theta_*$ \cite{starr2011brouwer}.
These hypotheses hold for $C$ and $F_n$. Since
$\theta_*=\Pi_C(\theta_*-g_n(\theta_*))$, differentiating the
squared distance from $\theta_*-g_n(\theta_*)$ to
$\theta_*+\lambda(\theta'-\theta_*)$ at $\lambda=0$ from the
right gives
\[
 0\le 2\ip{g_n(\theta_*)}{\theta'-\theta_*}
 \quad(\theta'\in C).
\]
Therefore
\[
S_n(b_{\theta_*})[b_{\theta_*}-b_{\theta'}]
 =\ip{g_n(\theta_*)}{\theta_*-\theta'}\le0.
\]
Taking $\theta'=\theta_*$ shows that the supremum in
\eqref{eq:vi} equals zero.

\smallskip\noindent
\textbf{Step 4. Gap computation and measurable selection.}
For each $\theta$ the gap is the value of a linear program
over $C$. If $\mathcal V(C)$ is its finite vertex set, then
\[
 \gap_n(b_\theta)
 =\max_{\theta'\in C}\ip{g_n(\theta)}{\theta-\theta'}
 =\max_{v\in\mathcal V(C)}\ip{g_n(\theta)}{\theta-v}.
\]
The finite maximum is continuous in $\theta$ and measurable
in the sample. For a fixed dense sequence
$(\theta_j)_{j\ge1}$ in $C$, define
\[
 j_\eta=\min\left\{j\ge1:\gap_n(b_{\theta_j})\le\eta\right\},\qquad
 \{j_\eta=j\}
  =\left\{\gap_n(b_{\theta_j})\le\eta\right\}
       \cap\bigcap_{1\le i<j}\left\{\gap_n(b_{\theta_i})>\eta\right\}.
\]
Continuity at a zero-gap point and $\eta>0$ ensure that the
set in the minimum is nonempty. The event formula proves
that $b_{\theta_{j_\eta}}$ is measurable. The same
calculation for \eqref{eq:fullfield} uses $w_i=1$,
evaluates the basis at $(Z_i,t_i)$, replaces the columns
of $A_i$ by
$\varphi_j+t_i(\partial_t\varphi_j+D_z\varphi_j\,V_i)$
at that point, and replaces the offset $X_i$ by $V_i$.
The field remains affine, so the projection and selection
arguments apply.
\end{proof}

Two features of MeanFlow model motivate working with the update at a fixed
destination. Substituting a conditional velocity changes the scalar
squared residual, and an average over destinations can miss the
particular interval used by the sampler.

\begin{proposition}[Scalar loss and a fixed destination]\label{prop:loss_trace}
Write $\mathcal R_u^D=u+(t-r)(\partial_tu+D_zu\,D)-D$ and
evaluate these functions at $(Z_t,r,t)$. For this proposition allow
a general pair $(r,t)$ independent of $(X,G)$ with $0\le r\le t\le1$,
so that the destination may also be random.
\begin{enumerate}
\renewcommand{\labelenumi}{(\roman{enumi})}
\item If the residuals are square-integrable, then
\begin{equation}
 \E\left[\norm{\mathcal R_u^V}^2\right]=\E\left[\norm{\mathcal R_u^v}^2\right]+
 \E\left[\norm{((t-r)D_zu-I)(V-v)}^2\right].
 \label{eq:conditionalvariance}
\end{equation}

\item Suppose Assumption~\ref{ass:bounded} holds, $a\in(0,1)$,
the pair law is supported on $a\le r\le t\le1$, and
$\mathbb P(r=a)=0$. There exist smooth candidates whose joint
population residual tends to zero, but whose $\mathcal{W}_2$ error
to $\law(Z_a)$ at the step $(a,1)$ is a strictly positive constant.
\end{enumerate}
\end{proposition}

\begin{proof}
Let $\mathcal G=\sigma(Z_t,r,t)$ and
$M_u=(t-r)D_zu-I$. Independence of $(r,t)$ from $(X,G)$
implies $\E[V\mid\mathcal G]=v(Z_t,t)$. Subtracting the two
residuals gives
$\mathcal R_u^V-\mathcal R_u^v=M_u(V-v)$. Since both
$\mathcal R_u^v$ and $M_u$ are $\mathcal G$-measurable,
\[
 \E\left[\ip{\mathcal R_u^v}{M_u(V-v)}\mid\mathcal G\right]
 =\ip{\mathcal R_u^v}{M_u\,\E[V-v\mid\mathcal G]}=0.
\]
Expanding the squared norm and taking expectations proves
\eqref{eq:conditionalvariance}. The additional variance term
depends on the candidate through $D_zu$ in general.

On $a\le r\le t\le1$, write $\Phi_{r,t}$ for the physical-time
flow. Lemma~\ref{lem:transport} gives it explicitly as
$\Phi_{r,t}(z)=r\phi_{r^{-1}-1,t^{-1}-1}(z/t)$. Indeed,
$v(z,t)=(z-m_{t^{-1}-1}(z/t))/t$, and differentiating $y=z/t$
along a physical characteristic gives 
\[
\frac{\dd y}{\dd s}=m_s(y).
\]
The positive cutoff $a$ keeps this change of variables
smooth. By \eqref{eq:meanflow-exact}, the exact mean velocity $u_*$
extends smoothly to $r=t$. Equation~\eqref{eq:meanflow-identity}
gives $\mathcal R_{u_*}^v=0$.
The flow transport property also gives
\[
(\Phi_{a,1})\push\law(G)=\law(Z_a).
\]

Choose $c\ne0$ and a smooth function $\chi$ supported in $[-1,1]$
with $\chi(0)=1$. Let $u_\varepsilon=u_*+c\chi((r-a)/\varepsilon)$.
The derivatives in the residual hold $r$ fixed, so
$\mathcal R_{u_\varepsilon}^v=c\chi((r-a)/\varepsilon)$ and
\[
 \E\left[\norm{\mathcal R_{u_\varepsilon}^v}^2\right]
 \le \norm{c}^2\norm{\chi}_\infty^2\,
         \mathbb P(a\le r\le a+\varepsilon)\longrightarrow 0 .
\]
The limit uses continuity from above and $\mathbb P(r=a)=0$.
At $(r,t)=(a,1)$ the output is
$\Phi_{a,1}(G)-(1-a)c$. The coupling by translation gives
a $\mathcal{W}_2$ upper bound of $(1-a)\norm{c}$. For every
coupling $(U_1,U_2)$ of the two output laws, Jensen's inequality
gives 
\[
\E\left[\norm{U_1-U_2}^2\right]\ge\norm{\E[U_1]-\E[U_2]}^2
=(1-a)^2\norm{c}^2.
\]
The distance is therefore exactly
$(1-a)\norm{c}$ for every $\varepsilon>0$.
\end{proof}

\subsection{A finite-sample bound for the empirical gap}\label{sec:oracle}

We use the characteristic integration by parts of
Nath et al.~\cite[Appendix~B.4]{stability} and retain both the boundary
and mixed terms. We treat the two time parameterizations together.
On $[l,L]$ of length $H=L-l>0$, write $Y_s$ for the interpolant,
$\zeta$ for its observed velocity, and $s_\partial$ for the initial
sampling time. The two choices are
\[
\begin{array}{c|ccccc}
 & [l,L] & Y_s & \zeta & \omega(s) & s_\partial\\ \hline
 \text{Normalized time} & [\ell,B] & G+sX & X & B-s & \ell\\
 \text{Physical time} & [0,1] & Z_s & V & -s & 1
\end{array}
\]
In normalized time we use Assumption~\ref{ass:bounded} and the
training law in \eqref{eq:time-law} with $r=a_B$. In physical time we use
Assumption~\ref{ass:full} and uniform training time. Let
$\nu_s=\law(Y_s)$, $m_s(y)=\E[\zeta\mid Y_s=y]$, and
$\mathcal D b=\partial_s b+D_y b\,m_s$. Write $\Psi_{q,s}$ for
the flow of $m$ from $s$ to $q$, so $\Psi=\phi$ in normalized time
and $\Psi=\Phi$ in physical time. For $q_\tau=s+\tau\omega(s)$, let
\begin{equation}
 b_*(y,s)=\int_0^1 m_{q_\tau}(\Psi_{q_\tau,s}(y))\,\dd\tau,
 \qquad e=b-b_*,\qquad R_b=b-m_s-\omega\mathcal D b .
 \label{eq:common-target}
\end{equation}
This gives \eqref{eq:target} in normalized time and
$u_*(z,0,t)$ in \eqref{eq:meanflow-exact} in physical time.
Let $\E_U$ denote expectation for uniform $s$ on $[l,L]$ and
conditional law $\nu_s$ of the state. Write
\[
 \norm{f}_U^2=\E_U\left[\norm{f(Y_s,s)}^2\right],\qquad
 \norm{f}_\partial^2=\E_{\nu_{s_\partial}}\left[\norm{f(Y,s_\partial)}^2\right],
 \qquad S(b)[f]=\E_U\left[\ip{f}{R_b}\right].
\]

To integrate $S(b)[f]$ by parts, we first establish transport of the
marginals and integrability of the derivatives along the flow.
In physical time, transport from the Gaussian endpoint also provides
the exponential moment needed for truncation.
\begin{lemma}[Characteristic regularity]\label{lem:characteristics}
In either model above, $(\Psi_{q,s})\push\nu_s=\nu_q$ for all
$q,s\in[l,L]$, and $R_b=e-\omega\mathcal D e$ for $b\in\mathcal C$
in \eqref{eq:spline-class}. In physical time, Assumption~\ref{ass:full}
implies
\[
 \E\left[e^{\kappa_v\norm{X}^2}\right]\le 2^{d/2}e^{K_v^2/4},
 \qquad \kappa_v=\frac18 e^{-2L_v}.
\]
Let $Y_s^{\mathrm{ode}}=
\Psi_{s,l}(Y_l)$ with $Y_l\sim\nu_l$. For any $C^1$ field $f$
whose value and first derivatives have uniform polynomial growth
in the state, the pairings $\ip{f}{e}$ and $\norm{e}^2$ along
$Y_s^{\mathrm{ode}}$ are absolutely continuous with integrable
endpoint values and integrable chain rule terms. The field $e$
itself belongs to this test class, and
\[
 \norm{e}_U+\norm{e}_\partial+\norm{\mathcal D e}_U+\norm{R_b}_U<\infty .
\]
\end{lemma}

\begin{proof}
In normalized time Lemma~\ref{lem:transport} gives transport and
$\norm{m_s(y)}\le M$, $\norm{D_y m_s(y)}\le BM^2$. Differentiating
\eqref{eq:posterior} with respect to $s$ gives
\[
 \partial_s m_s(y)
 =\int_{B_M}(x-m_s(y))(y\cdot x-s\norm{x}^2)\,\pi_{s,y}(\dd x),
\]
and
\[
 \norm{\partial_s m_s(y)}\le 2M(M\norm{y}+BM^2).
\]
In physical time $m_s(y)=v(y,s)$. For $s\in I=[-\epsilon/2,1+\epsilon/2]$,
Assumption~\ref{ass:full} gives $\norm{D_y m_s}\le L_v$ and
$\norm{\partial_s m_s(y)}\le K_v(1+\norm{y})^{p_v}$. In particular,
\[
 \norm{v(y,s)}\le \norm{v(0,s)}+L_v\norm{y}\le K_v+L_v\norm{y}.
\]
Applying Gr\"onwall's inequality
to the flow equation in either time direction and to
$\partial_q D_y\Psi_{q,s}=D_y m_q(\Psi_{q,s})D_y\Psi_{q,s}$
with $D_y\Psi_{s,s}=I_d$ gives, for $L_m=BM^2$ or $L_v$, respectively,
\begin{equation}
 \norm{\Psi_{q,s}(y)}\le C(1+\norm{y}),\qquad
 \norm{D_y\Psi_{q,s}(y)}\le e^{L_m|q-s|}\le C .
 \label{eq:common-flow}
\end{equation}
Here $q,s$ range over $[\ell,B]$ or $I$, respectively.
In normalized time the constants may depend on $B$.

For transport in physical time fix $q\in[0,1]$ and $g\in C_c^1(\R^d)$.
By flow composition, $\psi(t,z)=g(\Phi_{q,t}(z))$ solves
$\partial_t\psi+D_z\psi\,v=0$. Its spatial support lies in
$\Phi_{t,q}(\operatorname{supp}g)$, uniformly bounded by
\eqref{eq:common-flow}. Thus its first derivatives are bounded.
Along \eqref{eq:interpolation}, the chain rule gives
$|\frac{\dd}{\dd t}\psi(t,Z_t)|\le C_g(1+\norm{V})$.
Since $\E\norm{V}\le\sqrt d+(\E\norm{X}^2)^{1/2}<\infty$,
differentiation under the expectation and conditioning on $Z_t$ give
\begin{align*}
 \frac{\dd}{\dd t}\E[\psi(t,Z_t)]
 &=\E[\partial_t\psi(t,Z_t)+D_z\psi(t,Z_t)V]\\
 &=\E[\partial_t\psi(t,Z_t)+D_z\psi(t,Z_t)v(Z_t,t)]=0 .
\end{align*}
Evaluating at $t$ and $q$ and using continuity at the endpoints
proves
\[
(\Phi_{q,t})\push\law(Z_t)=\law(Z_q).
\]
In particular, $\law(\Phi_{0,1}(G))=\mu$. Integrating \eqref{eq:fm-ode}
from $q$ to $1$ and using $\norm{v(y,s)}\le K_v+L_v\norm{y}$ gives,
for $0\le q\le1$,
\[
 \norm{\Phi_{q,1}(z)}
 \le \norm{z}+(1-q)K_v+L_v\int_q^1\norm{\Phi_{s,1}(z)}\,\dd s .
\]
Gr\"onwall's inequality gives
$\norm{\Phi_{0,1}(z)}\le e^{L_v}(\norm{z}+K_v)$. Thus
$\kappa_v\norm{\Phi_{0,1}(z)}^2\le(\norm{z}^2+K_v^2)/4$, and hence
\[
 \E e^{\kappa_v\norm{X}^2}
 =\E e^{\kappa_v\norm{\Phi_{0,1}(G)}^2}
 \le e^{K_v^2/4}\E e^{\norm{G}^2/4}
 =2^{d/2}e^{K_v^2/4}.
\]

By flow composition, $\partial_s\Psi_{q,s}=-D_y\Psi_{q,s}\,m_s(y)$
at fixed $q$. With $F_\tau=\Psi_{q_\tau,s}(y)$ we therefore have
\[
 \partial_s F_\tau=(1-\tau)m_{q_\tau}(F_\tau)
                   -D_y\Psi_{q_\tau,s}(y)m_s(y).
\]
Let $I_\tau(y,s)=m_{q_\tau}(F_\tau)$ and write
$\dot m_q(x)=\partial_q m_q(x)$ with $x$ fixed.
Since $q_\tau'=1-\tau$, the chain rule gives
\begin{align*}
 D_y I_\tau
   &=D_y m_{q_\tau}(F_\tau)D_y\Psi_{q_\tau,s}(y),\\
 \partial_s I_\tau
   &=(1-\tau)\dot m_{q_\tau}(F_\tau)
       +D_y m_{q_\tau}(F_\tau)\partial_s F_\tau .
\end{align*}
By \eqref{eq:common-flow} and the linear growth of $m$,
\[
 \norm{F_\tau}+\norm{\partial_s F_\tau}
 \le C(1+\norm{y}),\qquad \norm{D_y F_\tau}\le C .
\]
Using $\norm{D_y m_q}\le L_m$ and the growth bound on $\dot m_q$
therefore yields, uniformly in $s\in[l,L]$,
\[
 \sup_{0\le\tau\le1}
 \left(\norm{I_\tau}+\norm{D_y I_\tau}+\norm{\partial_s I_\tau}\right)
 \le C(1+\norm{y})^p .
\]
This bound is locally uniform in $y$. Differentiating
\eqref{eq:common-target} under the integral gives
\[
 Db_*(y,s)=\int_0^1 DI_\tau(y,s)\,\dd\tau,\qquad
 \norm{b_*(y,s)}+\norm{Db_*(y,s)}\le C(1+\norm{y})^p .
\]
The formulas involve no division by $\omega(s)$ and remain
valid at the destination, where $\omega(s)=0$.
Integrating the flow equation gives
\[
y+\omega(s)b_*(y,s)=\Psi_{s+\omega(s),s}(y).
\]
Since $s+\omega(s)$ is constant, applying $\mathcal D$ gives
\[
0=m_s-b_*+\omega\mathcal D b_*,
\]
proving the residual identity.

Every $b$ in \eqref{eq:spline-class} is a finite sum of compactly
supported $C^1$ splines. Thus $e$ is an admissible test field.
For $g\in\{f,e\}$ write $g_s=g(Y_s^{\mathrm{ode}},s)$ and
$\dot g_s=(\mathcal D g)(Y_s^{\mathrm{ode}},s)$. The chain rule
gives 
\[
\frac{\dd g_s}{\dd s}=\dot g_s,
\]
and \eqref{eq:common-flow} yields
\begin{equation}
 \sup_{l\le s\le L}\left(\norm{g_s}^2+\norm{\dot g_s}^2\right)
 \le C(1+\norm{Y_l})^p .
 \label{eq:path-moments}
\end{equation}
In normalized time $\norm{Y_l}\le\norm{G}+\ell M$. In physical time
$Y_l=X$, so the exponential moment bound gives
\[
 \E(1+\norm{Y_l})^p
 \le C_{p,\kappa_v}\E e^{\kappa_v\norm{X}^2}
 \le C_{p,\kappa_v}2^{d/2}e^{K_v^2/4}.
\]
Thus the bound in \eqref{eq:path-moments} is integrable in both cases.
Along each characteristic the product rule gives
\begin{equation}
 \frac{\dd}{\dd s}\ip{f_s}{e_s}
   =\ip{\dot f_s}{e_s}+\ip{f_s}{\dot e_s},\qquad
 \frac{\dd}{\dd s}\norm{e_s}^2=2\ip{e_s}{\dot e_s}.
 \label{eq:path-pairings}
\end{equation}
By the Cauchy--Schwarz inequality and \eqref{eq:path-moments}, the pairings
and their derivatives in \eqref{eq:path-pairings} are bounded
in absolute value by $C(1+\norm{Y_l})^p$. This proves absolute
continuity and integrability, including at both endpoints.
Finally, $|\omega|\le H$ gives
\[
 \norm{R_b}_U\le\norm{e}_U+H\norm{\mathcal D e}_U<\infty .
\]
This completes the proof.
\end{proof}

For the empirical update let $\xi$ be a training draw, and write
$P$ for its law and $P_n$ for the empirical measure of $n$ draws.
At $(Y_s,s)$ let
\begin{equation}
 R_b^{\mathrm{obs}}=b-\zeta-\omega\left(\partial_s b+D_y b\,\zeta\right),
 \qquad F_b(\xi)=w\ip{b-b_\circ}{R_b^{\mathrm{obs}}},
 \label{eq:observed-field}
\end{equation}
where $b_\circ\in\mathcal C$ is deterministic. In normalized
time we use \eqref{eq:weights} and \eqref{eq:scores}. In physical
time $w=1$, and writing $u(z,t)=u(z,0,t)$ we obtain
\begin{equation}
 S_n(u)[f]=\frac1n\sum_{i=1}^n
    \ip{f(Z_i,t_i)}{\mathcal R_u^{V_i}(Z_i,t_i)},
 \qquad S(u)[f]=\E_U\left[\ip{f(Z_t,t)}{\mathcal R_u^v(Z_t,t)}\right].
 \label{eq:fullfield}
\end{equation}
Here $\mathcal R_u^V$ is the residual of
Proposition~\ref{prop:loss_trace} at $r=0$. With the target fixed,
the directional derivative of \eqref{eq:training-loss} is twice
$S_n(u)[f]$, in agreement with \eqref{eq:normalized-update}.

We next bound the functions in \eqref{eq:observed-field} uniformly
over the spline class to control their empirical averages.
\begin{lemma}[Empirical field and truncation]\label{lem:empirical}
In either model above, let Assumption~\ref{ass:sampling} hold.
For $\mathcal C$ in \eqref{eq:network-representation}, let $J=dN_h$
be the number of output weights and $K=\max\{1,K_0,K_x,K_t\}$.
The coefficients lie in $[-K,K]^J$. The time weights satisfy
$0<w\le W=\sup w$, with $W\le(1+B)^2$ in normalized time and
$W=1$ in physical time. For every bounded measurable $g$ and
every $b\in\mathcal C$,
\begin{equation}
 P[w g(Y_s,s)]=\E_U[g(Y_s,s)],\quad
 PF_b=S(b)[b-b_\circ],\quad P_n F_b=S_n(b)[b-b_\circ].
 \label{eq:field-means}
\end{equation}
In normalized time take $D=\Omega$, $m_D=M$. In physical time
let $\Gamma=\max\{\norm{X},\norm{G}\}$, $D=\{\Gamma\le R\}$ and
$m_D=2R$ for $R>0$. For sufficiently large constants $C_d\ge1$
depending only on $d$, let
\begin{equation}
 Q=C_d(1+K)(1+H)(1+m_D),\qquad L_0=C_d WQ(1+H)(1+m_D)/h.
 \label{eq:empirical-constants}
\end{equation}
Then $\norm{b},\norm{R_b^{\mathrm{obs}}}\le Q$ on $D$.
For $b,b'\in\mathcal C$ at coefficient sup distance $\rho$,
\begin{equation}
 \norm{b-b'}_\infty\le C_d\rho,\qquad
 |F_b-F_{b'}|\mathbf1_D\le L_0\rho .
 \label{eq:field-lipschitz}
\end{equation}
In normalized time $P(D^c)=\beta=0$. In physical time, with
$\kappa_v$ as in Lemma~\ref{lem:characteristics},
\begin{equation}
 P(D^c)\le C e^{-\kappa_v R^2},\qquad
 \sup_{b\in\mathcal C}|P(F_b\mathbf1_{D^c})|
 \le \beta:=C(1+K)^2 e^{-\kappa_v R^2/2}.
 \label{eq:field-tail}
\end{equation}
\end{lemma}

\begin{proof}
The draws are independent copies by Assumption~\ref{ass:sampling}.
Proposition~\ref{prop:update} gives the normalized weight bound
and $p_s(s)w(s)=1/H$ for the training density $p_s$. In physical
time $p_s=w=1$. This proves the first identity in
\eqref{eq:field-means}. Since $\E[\zeta\mid Y_s,s]=m_s(Y_s)$,
\eqref{eq:observed-field} gives
\[
 \E[R_b^{\mathrm{obs}}\mid Y_s,s]
 =b-m_s-\omega\left(\partial_s b+D_y b\,m_s\right)=R_b.
\]
Conditioning in $PF_b$ and using the weighted law gives the
population identity. The empirical identity follows from
\eqref{eq:scores} and \eqref{eq:fullfield}.

The bounds in \eqref{eq:spline-class} and
Lemma~\ref{lem:spline}(ii)--(iii) give
$\norm{b}_\infty+\norm{Db}_\infty\le C_d K$,
$\norm{b-b'}_\infty\le C_d\rho$ and
$\norm{D(b-b')}_\infty\le C_d\rho/h$, with $D b$ denoting the
space-time derivative. On $D$, $\norm{\zeta}\le m_D$ almost surely.
Since $|\omega|\le H$ and $h\le1$, \eqref{eq:observed-field} yields
\begin{align*}
 \norm{R_b^{\mathrm{obs}}}
 &\le C_d K+m_D+C_d H K(1+m_D)\le Q,\\
 \norm{R_b^{\mathrm{obs}}-R_{b'}^{\mathrm{obs}}}
 &\le C_d\rho+C_d H(1+m_D)\rho/h
 \le C_d(1+H)(1+m_D)\rho/h,\\
 |F_b-F_{b'}|
 &\le W\left(\norm{b-b'}\norm{R_b^{\mathrm{obs}}}
       +\norm{b'-b_\circ}\norm{R_b^{\mathrm{obs}}-R_{b'}^{\mathrm{obs}}}\right)
 \\
 &\le C_d W Q(1+H)(1+m_D)\rho/h .
\end{align*}
This proves \eqref{eq:field-lipschitz}. In physical time the same
residual estimate with $2\Gamma$ in place of $m_D$ gives
\[
|F_b|\le C_d(1+K)^2(1+\Gamma),
\]
on the whole sample space.
Since $\kappa_v\le1/8$, Lemma~\ref{lem:characteristics} and the
Gaussian moment formula give
\[
 \E e^{\kappa_v\Gamma^2}
 \le \E e^{\kappa_v\norm{X}^2}+\E e^{\kappa_v\norm{G}^2}
 \le 2^{d/2}e^{K_v^2/4}+(1-2\kappa_v)^{-d/2}.
\]
Markov's inequality gives the probability bound in
\eqref{eq:field-tail}. For each $q\ge0$, using
$(1+x)^q\le C_{q,\kappa_v} e^{\kappa_v x^2/2}$ for $x\ge0$ gives
\begin{equation}
 \E\left[(1+\Gamma)^q\mathbf 1_{\{\Gamma>R\}}\right]
 \le C_{q,\kappa_v} e^{-\kappa_v R^2/2}\E e^{\kappa_v\Gamma^2}.
 \label{eq:tailfull}
\end{equation}
The choice $q=1$ proves the remaining estimate in \eqref{eq:field-tail}.
\end{proof}

Since $\omega$ vanishes at the destination, integration by parts
leaves a boundary term at the initial sampling time $s_\partial$.
\begin{lemma}[Characteristic energy and endpoint control]\label{lem:energy}
For $b\in\mathcal C$ and $f$ as in Lemma~\ref{lem:characteristics},
\begin{equation}
 S(b)[f]=\E_{\nu_{s_\partial}}\left[\ip{f}{e}\right]+
              \E_U\left[\ip{\omega\mathcal D f}{e}\right],\qquad
 S(b)[e]=\frac12\left(\norm{e}_U^2+\norm{e}_\partial^2\right).
 \label{eq:energy}
\end{equation}
In normalized time the map $T_b$ in
\eqref{eq:target} satisfies
\begin{equation}
 \mathcal{W}_2\left(\left(T_b(\cdot,l)\right)\push\nu_l,\nu_L\right)
 \le H\norm{e}_\partial
 \le H\norm{R_b}_U.
 \label{eq:maps}
\end{equation}
\end{lemma}

\begin{proof}
Let $Y_s^{\mathrm{ode}}$ be a characteristic path initialized with
law $\nu_l$. Define
\[
 a(s)=\E\left[\ip{f(Y_s^{\mathrm{ode}},s)}{e(Y_s^{\mathrm{ode}},s)}\right].
\]
By Lemma~\ref{lem:characteristics} the marginals are $\nu_s$.
The integrable bound in \eqref{eq:path-moments} allows us to
take expectations in the integrated form of \eqref{eq:path-pairings}. Thus
\[
 a'(s)=\E_{\nu_s}\left[\ip{\mathcal D f}{e}+\ip{f}{\mathcal D e}\right]
\]
almost everywhere by Fubini's theorem. Since
$R_b=e-\omega\mathcal D e$ by Lemma~\ref{lem:characteristics}
and $\omega'=-1$, integration by parts gives
\[
 S(b)[f]=-\frac1H[\omega(s)a(s)]_l^L+
                   \E_U\left[\ip{\omega\mathcal D f}{e}\right].
\]
In either case $-[\omega(s)a(s)]_l^L/H=a(s_\partial)$. Taking
$f=e$ and using $R_b=e-\omega\mathcal D e$ gives
\[
 S(b)[e]=\norm{e}_\partial^2+\E_U\left[\ip{\omega\mathcal D e}{e}\right]
        =\norm{e}_\partial^2+\norm{e}_U^2-S(b)[e],
\]
which proves the second equality in \eqref{eq:energy}.
For the normalized case, take $Y_l^{\mathrm{ode}}\sim\nu_l$
and set $Y_s^{\mathrm{ode}}=\phi_{s,l}(Y_l^{\mathrm{ode}})$.
By Lemma~\ref{lem:transport}, $Y_L^{\mathrm{ode}}\sim\nu_L$.
From \eqref{eq:target},
\[
 T_b(Y_l^{\mathrm{ode}},l)-Y_L^{\mathrm{ode}}
 =T_b(Y_l^{\mathrm{ode}},l)-T_{b_*}(Y_l^{\mathrm{ode}},l)
 =H e(Y_l^{\mathrm{ode}},l).
\]
These two random variables form a coupling of
$\left(T_b(\cdot,l)\right)\push\nu_l$ and $\nu_L$. Its squared cost is
$H^2\norm{e}_\partial^2$, giving the first inequality in
\eqref{eq:maps}. Along the same characteristic, \eqref{eq:residual}
gives
\[
\frac{\dd}{\dd s}T_b(Y_s^{\mathrm{ode}},s)
 =-R_b(Y_s^{\mathrm{ode}},s).
\]
Since $T_b(Y_L^{\mathrm{ode}},L)=Y_L^{\mathrm{ode}}$, integration
gives 
\[
H e(Y_l^{\mathrm{ode}},l)=
\int_l^L R_b(Y_s^{\mathrm{ode}},s)\,\dd s.
\]
Consequently,
\begin{align*}
 H^2\norm{e}_\partial^2
 &\le H\int_l^L \E\left[\norm{R_b(Y_s^{\mathrm{ode}},s)}^2\right]\,\dd s\\
 &=H\int_l^L\int_{\R^d}\norm{R_b(y,s)}^2\,\nu_s(\dd y)\,\dd s
   =H^2\norm{R_b}_U^2 .
\end{align*}
The inequality is the Cauchy--Schwarz inequality in time. The equality uses
the true marginal at each $s$, completing the proof of \eqref{eq:maps}.
\end{proof}

We apply the energy identity with a deterministic comparison
$b_\circ\in\mathcal C$. Let $c=b_\circ-b_*$ and define its approximation
error by
\begin{equation}
 \mathfrak A^2=\norm{c}_U^2+\norm{c}_\partial^2
                         +\norm{\omega\mathcal D c}_U^2 .
 \label{eq:approxnorm}
\end{equation}

The oracle inequality combines the boundary term of
Lemma~\ref{lem:energy} with a concentration bound for the empirical update. Its variance is
controlled by the distance to the comparison function, which allows
part of the sampling error to be absorbed into the left-hand side.

\begin{proposition}[Endpoint oracle inequality]\label{prop:oracle}
Let Assumption~\ref{ass:sampling} hold and use either the normalized
model under Assumption~\ref{ass:bounded} or the physical-time model
under Assumption~\ref{ass:full}. Fix $b_\circ\in\mathcal C$ and use
the constants and event $D$ of Lemma~\ref{lem:empirical}.
For each $0<\delta<1$, with probability at least
$1-\delta-nP(D^c)$ every $\widehat b\in\mathcal C$ with
$\gap_n(\widehat b)\le\eta$ satisfies
\begin{align}
 &\norm{\widehat b-b_*}_\partial^2+\norm{\widehat b-b_*}_U^2
 \nonumber
 \\
 &\le C\left[
 \eta+\mathfrak A^2+\beta+
 \frac{WQ^2}{n}\left\{
 J\log\left(3+C_d n(1+K)(1+L_0)\right)+\log(2/\delta)
 \right\}\right].
 \label{eq:oracle}
\end{align}
\end{proposition}

\begin{proof}
Set $F_b^D=F_b\mathbf 1_D$ with $F_b$ from \eqref{eq:observed-field}.
By Lemma~\ref{lem:empirical}, on $D$ the direction
$b-b_\circ$ has norm at most $2Q$, so $|F_b^D|\le2WQ^2$.
Equation~\eqref{eq:field-means} gives $\E[w]=1$ and hence $W\ge1$.
Using $w^2\le Ww$ and \eqref{eq:field-means}, we obtain
\[
 \operatorname{Var}(F_b^D)
 \le \E\left[w^2Q^2\norm{b-b_\circ}^2\mathbf 1_D\right]
 \le WQ^2\norm{b-b_\circ}_U^2.
\]
Partition the coefficient box into sup-norm cubes of diameter
at most $\rho=[C_d n(1+L_0)]^{-1}$ and select one point of
the class from each occupied cube. The resulting net
$\mathcal N$ has at most $(1+4K/\rho)^J$ points. Write
$x_\delta=\log(2|\mathcal N|/\delta)$.
For each fixed $\bar b\in\mathcal N$, set
$U_i:=P F_{\bar b}^D-F_{\bar b}^D(\xi_i)$. The $U_i$ are
independent and centered, with
\[
 |U_i|\le b_0:=4WQ^2,\qquad
 \sum_{i=1}^n\E[U_i^2]
 \le v_{\bar b}:=n WQ^2\norm{\bar b-b_\circ}_U^2.
\]
The bounded-summand form of Bernstein's inequality
\cite[Chapter~2]{boucheron2013concentration} gives
\[
 \mathbb P\left\{\sum_{i=1}^n U_i>
      \sqrt{2v_{\bar b}x_\delta}+\frac{2b_0x_\delta}{3}\right\}
 \le e^{-x_\delta}.
\]
Dividing the threshold by $n$ and taking a union bound over
$\mathcal N$ yields an event of probability at least
$1-|\mathcal N|e^{-x_\delta}\ge1-\delta$ on which
\begin{equation}
 (P-P_n)F_{\bar b}^D
 \le C Q\sqrt{\frac{W x_\delta}{n}}\norm{\bar b-b_\circ}_U
       +C WQ^2\frac{x_\delta}{n}
 \qquad(\bar b\in\mathcal N).
 \label{eq:net-bernstein}
\end{equation}

For any candidate $b$, choose $\bar b$ within coefficient
distance $\rho$. By \eqref{eq:field-lipschitz},
\[
\left|(P-P_n)\left(F_b^D-F_{\bar b}^D\right)\right|\le2L_0\rho.
\]
The first bound in \eqref{eq:field-lipschitz} also gives
\[
\norm{\bar b-b_\circ}_U\le
\norm{b-b_\circ}_U+C_d\rho.
\]
Applying Young's inequality
in \eqref{eq:net-bernstein}, and then using these two estimates,
yields
\begin{align*}
 (P-P_n)F_b^D
 &\le \frac1{32}\norm{\bar b-b_\circ}_U^2
        +C WQ^2x_\delta/n+2L_0\rho\\
 &\le \frac18\norm{b-b_\circ}_U^2
        +C WQ^2x_\delta/n .
\end{align*}
In the second inequality, the terms $2L_0\rho$ and $C_d\rho^2$
are of order $1/n$ and can be absorbed since $W,Q\ge1$ and
$x_\delta\ge\log2$. The entropy contribution is at most
\[
 \mathsf B_n=\frac{C WQ^2}{n}
 \left[J\log\left(3+C_d n(1+K)(1+L_0)\right)+\log(2/\delta)\right].
\]
With probability at least $1-nP(D^c)$ all observed draws lie in
$D$. On the intersection with the Bernstein event,
$P_nF_b^D=P_nF_b$ for every $b$ and
$|P F_b-P F_b^D|\le\beta$ by Lemma~\ref{lem:empirical}. Thus
\[
(P-P_n)F_b\le \norm{b-b_\circ}_U^2/8+\mathsf B_n+\beta
\]
holds simultaneously for the full class.

Apply this bound at $\widehat b$ and set
$E=\norm{e}_U^2+\norm{e}_\partial^2$ for $e=\widehat b-b_*$.
Since $b_\circ\in\mathcal C$, \eqref{eq:vi} and \eqref{eq:field-means}
give 
\[
P_nF_{\widehat b}=S_n(\widehat b)[\widehat b-b_\circ]\le\eta.
\]
By Lemma~\ref{lem:characteristics}, $c=b_\circ-b_*$ is an admissible
test field. By \eqref{eq:energy} and the
Cauchy--Schwarz inequality,
\begin{align*}
 |S(\widehat b)[c]|
 &\le \norm{c}_\partial\norm{e}_\partial
       +\norm{\omega\mathcal D c}_U\norm{e}_U\\
 &\le \left(\norm{c}_\partial^2+\norm{\omega\mathcal D c}_U^2\right)^{1/2}
       \sqrt E
 \le \mathfrak A\sqrt E.
\end{align*}
Using $e=(\widehat b-b_\circ)+c$ in \eqref{eq:energy} and
applying \eqref{eq:field-means} gives
\begin{align*}
 \frac12 E
 &=P_n F_{\widehat b}+(P-P_n)F_{\widehat b}+S(\widehat b)[c]\\
 &\le\eta+\mathsf B_n+\beta
       +\frac18\norm{\widehat b-b_\circ}_U^2+\mathfrak A\sqrt E\\
 &\le\eta+\mathsf B_n+\beta+\frac38 E+\frac94\mathfrak A^2 .
\end{align*}
The last inequality uses
$\norm{\widehat b-b_\circ}_U^2\le2\norm{e}_U^2+2\norm{c}_U^2$,
$\norm{c}_U^2\le\mathfrak A^2$, and
$\mathfrak A\sqrt E\le E/8+2\mathfrak A^2$.
Rearranging proves \eqref{eq:oracle} on an event of probability
at least $1-\delta-nP(D^c)$.
\end{proof}

\subsection{Spline approximation and the interval rate}\label{sec:splines}

For the class $\mathcal C$ in \eqref{eq:spline-class}, the coefficient
bounds control the spline and its first derivatives,
while affine reproduction determines the approximation order. Both
properties enter the oracle bound because the residual depends on
first derivatives.

\begin{proof}[Proof of Lemma~\ref{lem:spline}]
\textup{(i)} For $x\in[-1/2,1/2]$, the potentially nonzero terms have indices
$-1,0,1$, and
\[
 \beta(x+1)=\frac12\left(x-\frac12\right)^2,\quad
 \beta(x)=\frac34-x^2,\quad
 \beta(x-1)=\frac12\left(x+\frac12\right)^2.
\]
They are nonnegative, their sum is one, and
$\beta(x-1)-\beta(x+1)=x$. Translating by any integer gives
\[
\sum_{j\in\mathbb Z}\beta(x-j)=1 
\qquad\text{and}
\qquad\sum_{j\in\mathbb Z}j\beta(x-j)=x,
\qquad\text{for every $x\in\R$.}
\]
Taking tensor products of these nonnegative weights yields
\[
\sum_{j\in\mathbb Z^{d+1}} B_j(v)=1 \qquad\text{and}\qquad 
\sum_{j\in\mathbb Z^{d+1}} hjB_j(v)=v.
\]

\textup{(ii)} Let $\lambda(x)=(1-|x|)_+$. The identity
$\beta'(x)=\lambda(x+1/2)-\lambda(x-1/2)$ gives the derivative
of \eqref{eq:spline} in coordinate $\alpha$. 
Shifting the index in the first term of that difference gives
\begin{equation}
 \partial_\alpha b(v)=\sum_{j\in\mathbb Z^{d+1}}\frac{c_{j+e_\alpha}-c_j}{h}
 \lambda(v_\alpha/h-j_\alpha-1/2)
 \prod_{\substack{1\le\gamma\le d+1\\\gamma\ne\alpha}}\beta(v_\gamma/h-j_\gamma).
 \label{eq:spline-difference}
\end{equation}
For $x\in[0,1]$, $\lambda(x)+\lambda(x-1)=1$, so the integer
translates of $\lambda$ form a nonnegative partition of unity.
Thus \eqref{eq:spline} and \eqref{eq:spline-difference} are convex
combinations. By \eqref{eq:spline-class}, for $1\le\alpha\le d+1$,
\begin{align*}
 \norm{b(v)}_\infty
 &\le\sup_{j\in\mathbb Z^{d+1}}\norm{c_j}_\infty\le K_0,\\
 \norm{\partial_\alpha b(v)}_\infty
 &\le\sup_{j\in\mathbb Z^{d+1}}\frac{\norm{c_{j+e_\alpha}-c_j}_\infty}{h}
 \le\begin{cases}K_x,&1\le\alpha\le d,\\ K_t,&\alpha=d+1.\end{cases}
\end{align*}

\textup{(iii)} Let $a_j=c_j-c'_j$. Since
$\norm{a_{j+e_\alpha}-a_j}_\infty\le2\rho$, applying the convex
combinations in part~(ii) to $b-b'$ gives
\[
 \norm{b(v)-b'(v)}\le\sqrt d\,\rho,\qquad
 \norm{Db(v)-Db'(v)}
 \le\left(\sum_{\alpha=1}^{d+1}\norm{\partial_\alpha(b-b')(v)}^2\right)^{1/2}
 \le 2\sqrt{d(d+1)}\,\rho/h .
\]

\textup{(iv)} Since $\operatorname{supp}f\subseteq\mathcal B$,
$f(hj)=0$ for $j\notin J_h$. Fix $v$ and write
\[
f(hj)=f(v)+Df(v)(hj-v)+r_j(v),
\]
where the integral Taylor
remainder gives 
\[
\norm{r_j(v)}\le C_dD_2\norm{hj-v}^2.
\]
Whenever $B_j(v)$ or one of its first derivatives is nonzero,
$\norm{hj-v}\le C_d h$. The partition and first-moment identities,
together with their derivatives, give
\begin{align*}
 b_f(v)-f(v) &= \sum_{j\in\mathbb Z^{d+1}} r_j(v) B_j(v),\\
 \partial_\alpha b_f(v)-\partial_\alpha f(v)
             &=\sum_{j\in\mathbb Z^{d+1}} r_j(v)\,\partial_\alpha B_j(v).
\end{align*}
For the second equality, use
$\sum_{j\in\mathbb Z^{d+1}}\partial_\alpha B_j(v)=0$ and
$\sum_{j\in\mathbb Z^{d+1}}(hj-v)\partial_\alpha B_j(v)=e_\alpha$ with $v$ fixed
in the Taylor polynomial.
For each $v\in\R^{d+1}$, let
\[
 \mathcal J(v)=
 \left\{j\in\mathbb Z^{d+1}:
          |v_\gamma/h-j_\gamma|<3/2
          \text{ for }1\le\gamma\le d+1\right\}.
\]
The support of $\beta$ is $[-3/2,3/2]$, and $\beta$ and
$\beta'$ vanish at both endpoints. Hence $B_j(v)$ and its
first derivatives are zero if $j\notin\mathcal J(v)$,
including at a support boundary. Also $|\mathcal J(v)|\le3^{d+1}$
and $\norm{hj-v}\le \frac32\sqrt{d+1}\,h$ for every active index.
The Taylor remainder and the partition of unity give
\begin{align*}
 \norm{b_f(v)-f(v)}
 &\le \sum_{j\in\mathcal J(v)}\norm{r_j(v)}B_j(v)\\
 &\le C_dD_2h^2\sum_{j\in\mathcal J(v)}B_j(v)=C_dD_2h^2 .
\end{align*}
Differentiating the tensor product and using $\norm{\beta}_\infty\le1$
gives
\[
 |\partial_\alpha B_j(v)|
 =\frac1h\left|\beta'(v_\alpha/h-j_\alpha)
              \prod_{1\le\gamma\le d+1,\gamma\ne\alpha}\beta(v_\gamma/h-j_\gamma)\right|
 \le \frac{\norm{\beta'}_\infty}{h}.
\]
Thus for each $\alpha$,
\begin{align*}
 \norm{\partial_\alpha b_f(v)-\partial_\alpha f(v)}
 &\le \sum_{j\in\mathcal J(v)}
               \norm{r_j(v)}\,|\partial_\alpha B_j(v)|\\
 &\le |\mathcal J(v)|\,C_dD_2h^2\,\frac{\norm{\beta'}_\infty}{h}
 \le C_dD_2h .
\end{align*}
The same constant bounds the full derivative after enlarging
it by a dimension-dependent factor. The formulas hold at the
knots because $\beta$ is $C^1$ and the sums are locally finite,
so taking suprema over all $v$ proves \eqref{eq:splineapprox}.
\end{proof}

Applying \eqref{eq:splineapprox} requires a bound on the second derivatives
of the exact mean velocity. We obtain it from the posterior formula for
$m_s$ and the variational equations of its characteristic flow.

\begin{lemma}[Regularity of the normalized target]\label{lem:regularity}
Under Assumption~\ref{ass:bounded}, for every $B\ge0$ the target
\eqref{eq:target} extends
to $s\in[-2,B+2]$. There exist constants $C,p$ depending only on
$d,M$ such that throughout this interval
\begin{equation}
 \norm{b_*}\le M,\qquad \norm{D_y b_*}\le C e^{C(1+B)^2},\qquad
 \norm{D^j b_*(y,s)}\le
 C e^{C(1+B)^2}(1+B+\norm{y})^p\quad (0\le j\le2).
 \label{eq:regularity}
\end{equation}
\end{lemma}

\begin{proof}
Let $\langle f\rangle=\int_{B_M}f(x)\pi_{s,y}(\dd x)$
for the posterior from \eqref{eq:posterior}. For any coordinate
$i$ of $(y,s)$, the derivative of the normalized weight is the
weight multiplied by $P_i-\langle P_i\rangle$, where
$P_i=\partial_iP_s(y,x)$. More generally, differentiating the
ratio of the two integrals gives
\[
\partial_i\langle f\rangle
=\langle\partial_i f\rangle+\Cov(f,P_i),
\]
when $f$ depends on
$(y,s)$. For $f(x)=x$ this yields
\begin{align*}
 \partial_i m_s(y)&=\Cov(X,P_i),\\
 \partial_{ij}m_s(y)&=\Cov(X,\partial_{ij}P_s)
 +\left\langle (X-m_s(y))(P_i-\langle P_i\rangle)
                           (P_j-\langle P_j\rangle)\right\rangle .
\end{align*}
The second line follows by differentiating the two expectation
terms in the covariance in the first line. Here
$\partial_{y_i}P_s=s x_i$ and
$\partial_s P_s=y\cdot x-s\norm{x}^2$, and the nonzero
second derivatives are $\partial_{s y_i}P_s=x_i$ and
$\partial_{ss}P_s=-\norm{x}^2$. Thus, for $j\le2$,
\[
\norm{D^j m_s(y)}\le C(1+|s|+\norm{y})^2.
\]
We retain
the sharper $\norm{D_y m_s(y)}\le M^2|s|$ from
\eqref{eq:posterior} for the spatial flow estimates.

Write $X_q=\phi_{q,s}(y)$, $J_q=D_y\phi_{q,s}(y)$, and
$K_q=D_y^2\phi_{q,s}(y)$. With $A_q=D_y m_q(X_q)$,
differentiating the ODE in $y$ gives
\begin{align*}
 \partial_qJ_q &= A_qJ_q,\qquad J_s=I,\\
 \partial_qK_q &= A_qK_q+D_y^2m_q(X_q)[J_q,J_q],\qquad K_s=0 .
\end{align*}
For times in $[-2,B+2]$ we have
$\norm{X_q-y}\le M|q-s|$ and
\[
\int_{\min(s,q)}^{\max(s,q)}\norm{A_u}\,\dd u\le C(1+B)^2.
\]
The evolution operator $U(q,u)$ for the linear equation with
coefficient $A_q$ satisfies, by Gr\"{o}nwall's inequality,
\[
 \norm{U(q,u)}\le \exp\left(\int_{\min(u,q)}^{\max(u,q)}\norm{A_\xi}\,\dd\xi\right)\le e^{C(1+B)^2}.
\]
In particular $J_q=U(q,s)$. Variation of constants gives
\[
 K_q=\int_s^q U(q,u)D_y^2 m_u(X_u)[J_u,J_u]\,\dd u .
\]
Bounding the absolute integral using
$\norm{X_u}\le\norm{y}+M(B+4)$ proves
\[
\norm{K_q}\le C e^{C(1+B)^2}(1+B+\norm{y})^p.
\]

The terminal and initial time derivatives are
\begin{equation}
 \partial_q\phi_{q,s}(y)=m_q(X_q),\qquad
 \partial_s\phi_{q,s}(y)=-J_qm_s(y).
 \label{eq:flow-time-derivatives}
\end{equation}
For the second identity, differentiate
$\phi_{q,s}=\phi_{q,s+h}\circ\phi_{s+h,s}$ in $h$ at zero.

Differentiating \eqref{eq:flow-time-derivatives} yields
\begin{align*}
 \partial_{qq}\phi_{q,s}
   &= (\partial_q m_q)(X_q)+A_qm_q(X_q),\\
 \partial_{sq}\phi_{q,s}
   &=-A_qJ_qm_s(y),\qquad
 \partial_qJ_q=A_qJ_q,\\
 \partial_s J_q
   &=-K_q[\cdot,m_s(y)]-J_qD_y m_s(y),\\
 \partial_{ss}\phi_{q,s}
   &=-(\partial_sJ_q)m_s(y)-J_q(\partial_s m_s)(y).
\end{align*}
Each expression is bounded by
$C e^{C(1+B)^2}(1+B+\norm{y})^p$ by the estimates already
established.

For $\tau\in[0,1]$, set $q=q_\tau(s)=s+\tau(B-s)$,
$\alpha=1-\tau$, and $F_\tau(y,s)=\phi_{q_\tau(s),s}(y)$.
On the right-hand sides below, derivatives of $\phi_{q,s}$ and
$J_q$ treat $q$ and $s$ as independent variables before evaluation
at $q=q_\tau(s)$. Since $q_\tau'=\alpha$ and $q_\tau''=0$,
\eqref{eq:flow-time-derivatives} gives
\begin{align*}
 D_y F_\tau = J_q, \qquad
 D_y^2 F_\tau = K_q,
\end{align*}
and
\begin{align*}
 \partial_s F_\tau = \alpha m_q(X_q)-J_q m_s(y), \qquad
 \partial_s D_y F_\tau = \alpha A_qJ_q+\partial_s J_q .
\end{align*}
The second derivative in $s$ is
\[
 \partial_{ss}F_\tau
 =\alpha^2\partial_{qq}\phi_{q,s}(y)
    +2\alpha\partial_{sq}\phi_{q,s}(y)+\partial_{ss}\phi_{q,s}(y).
\]
In particular, the preceding estimates and $0\le\alpha\le1$ imply
\[
 \sup_{\tau\in[0,1]}
 \left(\norm{DF_\tau}+\norm{D^2F_\tau}\right)
 \le C e^{C(1+B)^2}(1+B+\norm{y})^p .
\]

To differentiate the integrand, write $m(x,q)=m_q(x)$,
$P_\tau=(F_\tau,q_\tau)$, and $I_\tau=m\circ P_\tau$.
For space-time directions $\xi=(\xi_y,\xi_s)$ and $\zeta$,
$DP_\tau[\xi]=(DF_\tau[\xi],\alpha\xi_s)$ and
$D^2P_\tau[\xi,\zeta]=(D^2F_\tau[\xi,\zeta],0)$. Thus
\begin{align*}
 DI_\tau[\xi]&=Dm(P_\tau)DP_\tau[\xi],\\
 D^2 I_\tau[\xi,\zeta]
   &=D^2m(P_\tau)[DP_\tau[\xi],DP_\tau[\zeta]]
     +D_y m_q(F_\tau)D^2F_\tau[\xi,\zeta].
\end{align*}
Using $\norm{F_\tau}\le\norm{y}+M(B+4)$ and $|q|\le B+2$ gives
\begin{align*}
 \norm{DI_\tau}+\norm{D^2I_\tau}
 &\le \norm{Dm(P_\tau)}\left(1+\norm{DF_\tau}+\norm{D^2F_\tau}\right)
       +\norm{D^2m(P_\tau)}(1+\norm{DF_\tau})^2\\
 &\le C e^{C(1+B)^2}(1+B+\norm{y})^p .
\end{align*}
This locally uniform bound permits differentiation under the
integral in \eqref{eq:target} through order two.
For the spatial derivative, \eqref{eq:posterior} and $J_q=U(q,s)$
give bounds independent of $y$,
\begin{align*}
 \norm{D_y b_*(y,s)}
 &\le \int_0^1\norm{D_y m_{q_\tau}(F_\tau)}\,\norm{J_{q_\tau}}\,\dd\tau\\
 &\le M^2(B+2)e^{C(1+B)^2}\le C e^{C(1+B)^2},
\end{align*}
and
\begin{align*}
 \norm{b_*(y,s)}
 \le \int_0^1\norm{m_{q_\tau}(F_\tau)}\,\dd\tau
 \le \int_0^1 M\,\dd\tau=M .
\end{align*}
The formula in \eqref{eq:target} is valid also at $s=B$ and
for $s>B$, since it only evaluates the flow at times between
$s$ and $B$. This proves the claimed extension.
\end{proof}

We now apply the regularity estimates to the cutoff and mesh
in \eqref{eq:interval-class}. The resulting approximation error
enters the oracle inequality through \eqref{eq:approxnorm}.

\begin{proof}[Proof of Proposition~\ref{prop:interval}]
We divide the proof into several steps.

\smallskip\noindent
\textbf{Step 1. Spline comparison and approximation.}
Take smooth cutoffs $\chi_R(y)$ and $\chi_{\ell,B}(s)$ that
equal one on $[-R,R]^d$ and $[\ell,B]$, respectively, and
vanish outside their enlargements by one. They can be obtained
by products of translated one-dimensional cutoffs whose first
two derivatives are bounded independently of $R,\ell,B$.
Write $\chi(y,s)=\chi_R(y)\chi_{\ell,B}(s)$, with $0\le\chi\le1$.
Set $f=\chi b_*$ and use $c_j=f(hj)$ for $b_\circ$.
By Lemma~\ref{lem:regularity}, $\norm{f}_\infty\le M$ and
\[
\norm{D_y f}_\infty\le M\norm{D_y\chi}_\infty+C e^{C(1+B)^2}\le K_x,
\]
for a suitable choice of $K_x$. For any space-time coordinates $i,j$,
\begin{align*}
 \partial_s f&=(\partial_s\chi)b_*+\chi\,\partial_s b_*,\\
 \partial_{ij} f&=(\partial_{ij}\chi)b_*+
    (\partial_i\chi)\partial_j b_*+(\partial_j\chi)\partial_i b_*
    +\chi\,\partial_{ij}b_* .
\end{align*}
On $\operatorname{supp}\chi$ we have $\norm{y}\le\sqrt d(R+1)$
and $-1\le s\le B+1$. Thus \eqref{eq:regularity} gives
\[
 \max\{\norm{\partial_s f}_\infty,\norm{D^2f}_\infty\}
 \le C_d\max_{0\le j\le2}\sup_{\operatorname{supp}\chi}\norm{D^j b_*}
 \le C e^{C(1+B)^2}(1+B+R)^p=:D_2 .
\]
The difference quotient in coordinate $\alpha$ satisfies
\[
 \frac{c_{j+e_\alpha}-c_j}{h}
  = \int_0^1 \partial_\alpha f(hj+\theta h e_\alpha)\,\dd\theta.
\]
With $K_t\ge D_2$ this verifies all coefficient constraints,
including edges meeting a knot outside the free box.

Let $c=b_\circ-b_*$ and set $\mathcal I_s=\{\norm{Y_s}_\infty\le R\}$.
On $\mathcal I_s$ the cutoff target equals $b_*$ together with
its first derivatives. By \eqref{eq:splineapprox},
\[
 \norm{c(Y_s,s)}\le C_dD_2h^2,\qquad
 \norm{(B-s)\mathcal D c(Y_s,s)}
       \le C_d B(1+M)D_2h.
\]
These inequalities hold also at $s=\ell$. On the complementary
event, $\norm{Y_s}\le BM+\norm{G}$ and
$\mathcal I_s^c\subseteq\{\norm{G}_\infty>R-BM\}$.
The coefficient bounds for $b_\circ$ and the derivative
bounds for $b_*$ in \eqref{eq:regularity} give, for $s\in[\ell,B]$,
\[
 \norm{c(Y_s,s)}^2+\norm{(B-s)\mathcal D c(Y_s,s)}^2
 \le C e^{C(1+B)^2}(1+B+R)^p(1+\norm{G})^p .
\]
For any fixed $q\ge0$, the Cauchy--Schwarz inequality and the union bound on
the $d$ Gaussian coordinates give
\begin{align*}
 \E\left[(1+\norm{G})^q\mathbf 1_{\{\norm{G}_\infty>u\}}\right]
 &\le \left(\E(1+\norm{G})^{2q}\right)^{1/2}
      \left(2d e^{-u^2/2}\right)^{1/2}
 \le C_{q,d}e^{-u^2/4}.
\end{align*}
Insert $u=R-BM=\sqrt{32\log(2n)}$. Taking the uniform-time
expectation and the expectation at the left endpoint in
\eqref{eq:approxnorm} now gives
\begin{equation}
 \mathfrak A^2\le C e^{C(1+B)^2}(1+B+R)^p\left(h^2+n^{-2}\right).
 \label{eq:approxrate}
\end{equation}

\smallskip\noindent
\textbf{Step 2. Parameters in the oracle inequality.}
For the box in \eqref{eq:interval-class}, counting the free knots and the $d$ output
coordinates gives
\[
 J\le d\left(1+\frac{2R+2}{h}\right)^d
          \left(1+\frac{H+2}{h}\right)
   \le C_d(1+R)^d(1+B)h^{-(d+1)} .
\]
By Lemma~\ref{lem:empirical} in normalized time, $D=\Omega$,
$\beta=0$, $W\le(1+B)^2$, and \eqref{eq:empirical-constants} gives
\[
 K=\max\{1,M+1,K_x,K_t\},\quad Q=C_d(1+K)(1+H)(1+M),
 \quad L_0\le C_d WQ^2/h .
\]

\smallskip\noindent
\textbf{Step 3. Finite-sample rate.}
Set
\[
 E_{\mathrm{int}}^2=\norm{\widehat b-b_*}_\ell^2+
                    \norm{\widehat b-b_*}_U^2,\qquad
 \Lambda_n=\log\left(3+C_d n(1+K)(1+L_0)\right).
\]
The bounds on $K,Q,W,J$ in Step 2 imply, for constants $C,p$
depending only on $d,M$,
\begin{align*}
 WQ^2 &\le C e^{C(1+B)^2}(1+B+R)^p,\\
 WQ^2 J &\le C e^{C(1+B)^2}(1+B+R)^p h^{-(d+1)}.
\end{align*}
In the second line, the factors $(1+R)^d(1+B)$ from the
count of coefficients are included in $(1+B+R)^p$ by
increasing $p$. On the event in Proposition~\ref{prop:oracle},
\eqref{eq:oracle} with $\beta=0$ and \eqref{eq:approxrate} give
\begin{align*}
 E_{\mathrm{int}}^2
 &\le C\eta+C\mathfrak A^2
        +\frac{C WQ^2}{n}\left[J\Lambda_n+\log(2/\delta)\right]\\
 &\le C\eta+C e^{C(1+B)^2}(1+B+R)^p
        \left[h^2+n^{-2}
           +\frac{h^{-(d+1)}\Lambda_n+\log(2/\delta)}{n}\right].
\end{align*}
Writing $\gamma=1/(d+3)$, we have
$n^\gamma\le h^{-1}=\lceil n^\gamma\rceil\le2n^\gamma$.
Therefore
\[
 \frac12 n^{-\gamma}\le h\le n^{-\gamma},\qquad
 h^2\le n^{-2\gamma},\qquad
 \frac{h^{-(d+1)}}{n}
     \le2^{d+1}n^{(d+1)\gamma-1}=2^{d+1}n^{-2\gamma}.
\]
Write $U=1+B$ and $N=1+\log(2n)$.
The definitions of $R,K,Q,L_0$ and the weight bound imply
\begin{align*}
 1+B+R&\le C U N^{1/2},\qquad W\le U^2,\\
 1+K&\le C e^{C U^2}\left(U N^{1/2}\right)^p,\qquad
 Q\le C(1+K)U,\\
 1+L_0&\le 1+C W Q^2/h
       \le C U^4(1+K)^2 n^\gamma .
\end{align*}
In the last line we used $h^{-1}\le2n^\gamma$. In particular,
\begin{align*}
 \log\left(3+C_d n(1+K)(1+L_0)\right)
 &\le C+(1+\gamma)\log n+4\log U+3\log(1+K)\\
 &\le C\left(U^2+N\right),
\end{align*}
where the second line uses
$\log(1+K)\le C+CU^2+p\log U+\frac p2\log N$.
Combining this inequality with the bounds on $h$, and using
$n^{-2}+(\log 2)/n\le C n^{-2\gamma}$, gives
\begin{align*}
 &h^2+n^{-2}
    +\frac{h^{-(d+1)}}n\log\left(3+C_d n(1+K)(1+L_0)\right)
    +\frac{\log(2/\delta)}n\\
 &\hspace{2em}\le C\left(U^2+N\right)n^{-2\gamma}+\frac{\log(1/\delta)}n.
\end{align*}
For the prefactor of the preceding squared error bound,
\[
 e^{CU^2}(1+B+R)^p\left(U^2+N\right)
 \le C e^{CU^2} U^{p+2} N^{p/2+1}
 \le C e^{C' U^2} N^{p/2+1}.
\]
Consequently, for constants $C,p'$ depending only on $d,M$,
\begin{align*}
 E_{\mathrm{int}}^2
 &\le C\eta+
    C e^{CU^2} N^{p'}\left(n^{-2\gamma}+\frac{\log(1/\delta)}n\right),\\
 E_{\mathrm{int}}
 &\le C\sqrt{\eta}+
    C e^{CU^2} N^{p'/2}
           \left(n^{-\gamma}+\sqrt{\frac{\log(1/\delta)}n}\right).
\end{align*}
Since $N=1+\log(2n)\le C(1+\log n)$, this has the form
\eqref{eq:rate} and proves \eqref{eq:interval}.

\smallskip\noindent
\textbf{Step 4. Spatial Lipschitz bound.}
The weights in \eqref{eq:spline-difference} sum to one, so
$|\partial_{y_\alpha}\widehat b_m(y,s)|\le K_x$ for all
$(y,s)\in\R^d\times\R$ and $1\le m,\alpha\le d$.
Integrating the derivative along each spatial line segment at
fixed $s$ gives
\begin{align*}
 \Lip_y(\widehat b)
 \le \sup_{(y,s)\in\R^d\times\R}
          \norm{D_y\widehat b(y,s)}_{\mathrm{op}}
 \le \sup_{(y,s)\in\R^d\times\R}
     \left(\sum_{m=1}^d\sum_{\alpha=1}^d
           |\partial_{y_\alpha}\widehat b_m(y,s)|^2\right)^{1/2}
 \le dK_x .
\end{align*}
This proves \eqref{eq:interval-lip}.
\end{proof}

\subsection{Proofs of the sampling guarantees}

\begin{proof}[Proof of Theorem~\ref{thm:one}]
Proposition~\ref{prop:update} gives a measurable fit with
gap at most $\eta$. Apply Proposition~\ref{prop:interval} on
$[0,A]$ and let $\mathsf E$ be the event on which
$\norm{\widehat b-b_*}_0\le\mathcal E_n(A,\delta,\eta)$
for every such fit. This event has probability at least
$1-\delta$. Fix a fit on $\mathsf E$. The fitted map in normalized time is
$T_{\widehat b}(y,0)=y+A\widehat b(y,0)$.
By \eqref{eq:maps}, scaling both laws by $a$ and using
$\nu_0=\law(G)$ and $\law(aY_A)=\law(Z_a)$, we get
\[
 \mathcal{W}_2\left(\law(\widehat Z_a\mid\widehat b),\law(Z_a)\right)
 \le aA\norm{\widehat b-b_*}_0
 \le (1-a)\mathcal E_n(A,\delta,\eta).
\]
For the stopping bias, the original pair $(X,Z_a)$ is a coupling
and
\begin{align*}
 \mathcal{W}_2^2(\law(Z_a),\mu)
 &\le \E\left[\norm{Z_a-X}^2\right]\\
 &=a^2\left(\E\norm{G}^2+\E\norm{X}^2-2\ip{\E[G]}{\E[X]}\right)
   =a^2(d+\E\norm{X}^2).
\end{align*}
Here we used independence and $\E [G]=0$. Taking square roots and
applying the triangle inequality gives \eqref{eq:main}.
\end{proof}

\begin{proof}[Proof of Corollary~\ref{cor:few}]
For each $i$, apply Proposition~\ref{prop:interval} to
$[s_{i-1},s_i]$ with confidence parameter $\delta/k$. Write
$E_i=\mathcal E_n(s_i,\delta/k,\eta_i)$ and let $b_{*,i}$
denote the exact mean velocity for destination $s_i$.
For each fixed $i$ the $n$ triples are independent, even if
the data are reused across intervals. Therefore a union bound
gives an event of probability at least $1-\delta$ on which,
for all $i$,
\[
 \norm{\widehat b_i-b_{*,i}}_{s_{i-1}}\le E_i,\qquad
 \Lip_y(\widehat b_i)\le L_i .
\]
Fix the fits on this event. Write
\[
 \widehat T_i(y)=y+\Delta_i\widehat b_i(y,s_{i-1}),\qquad
 T_i(y)=\phi_{s_i,s_{i-1}}(y)
       =y+\Delta_i b_{*,i}(y,s_{i-1}).
\]
The learned map has Lipschitz constant at most $1+\Delta_i L_i$.
Initialize both paths with the same fresh Gaussian
$\widehat Y_0=Y_0^{\mathrm{ode}}=G$, and set
$\widehat Y_i=\widehat T_i(\widehat Y_{i-1})$ and
$Y_i^{\mathrm{ode}}=T_i(Y_{i-1}^{\mathrm{ode}})$.
The exact state $Y_{i-1}^{\mathrm{ode}}$ has law $\nu_{s_{i-1}}$
by Lemma~\ref{lem:transport}. With $D_i$ the conditional
$L^2$ norm of $\widehat Y_i-Y_i^{\mathrm{ode}}$,
Minkowski's inequality gives
\begin{align*}
 D_i
 &\le \norm{\widehat T_i(\widehat Y_{i-1})
                    -\widehat T_i(Y_{i-1}^{\mathrm{ode}})}_{L^2}
     +\norm{(\widehat T_i-T_i)(Y_{i-1}^{\mathrm{ode}})}_{L^2}\\
 &\le (1+\Delta_i L_i)D_{i-1}+\Delta_i E_i .
\end{align*}
In these norms the fits are fixed and the expectation is over
the fresh Gaussian. Starting with $D_0=0$, induction yields
\[
D_k\le\sum_{i=1}^k\Delta_i E_i\prod_{j=i+1}^k(1+\Delta_j L_j).
\]

Let $\tau_i=(1+s_i)^{-1}$, so that $\tau_0=1$ and
$\tau_k=a$. Define $\widehat Z_i=\tau_i\widehat Y_i$ and
$Z_i^{\mathrm{ode}}=\tau_iY_i^{\mathrm{ode}}$. Conditional on
the training draws, $\widehat Z_k$ has law $\widehat\mu_{a,k}$,
and Lemma~\ref{lem:transport} gives
\[
 Z_k^{\mathrm{ode}}\sim
       \law\left(a(G+AX)\right)
       =\law\left(aG+(1-a)X\right)=\law(Z_a).
\]
Writing $\mathcal F_n$ for the sigma field of the training
draws, the common-Gaussian coupling therefore gives
\[
 \mathcal{W}_2^2\left(\widehat\mu_{a,k},\law(Z_a)\right)
 \le \E\left[\norm{\widehat Z_k-Z_k^{\mathrm{ode}}}^2
                   \mid\mathcal F_n\right]=a^2D_k^2.
\]
The interpolant coupling has squared cost
$\E\norm{Z_a-X}^2=a^2(d+\E\norm{X}^2)$, as in the proof
of Theorem~\ref{thm:one}. The triangle inequality now yields
\[
 \mathcal{W}_2(\widehat\mu_{a,k},\mu)
 \le aD_k+a\sqrt{d+\E[\norm{X}^2]}
 \le a\sum_{i=1}^k\Delta_i E_i
          \prod_{j=i+1}^k(1+\Delta_j L_j)
      +a\sqrt{d+\E[\norm{X}^2]},
\]
which is \eqref{eq:few}. To check the physical-time update,
use $\Delta_i=1/\tau_i-1/\tau_{i-1}$ and define
\[
\widehat u_i(z,\tau_i,\tau_{i-1})
 :=\left(z-\widehat b_i(z/\tau_{i-1},s_{i-1})\right)/\tau_{i-1}.
\]
Equation~\eqref{eq:physical-step} with $a_B=\tau_i$ and
$t=\tau_{i-1}$ immediately gives
\[
 \widehat Z_i=\widehat Z_{i-1}-(\tau_{i-1}-\tau_i)
        \widehat u_i\left(\widehat Z_{i-1},\tau_i,\tau_{i-1}\right).
\]
Each normalized map thus becomes one MeanFlow model evaluation
from physical time $\tau_{i-1}$ to $\tau_i$.
\end{proof}

\begin{proof}[Proof of Corollary~\ref{cor:log}]
Let $\gamma=1/(d+3)$. For fixed $k$, the bound on $L_j$ in
\eqref{eq:few}, together with $\Delta_j\le A$, gives
\[
 \prod_{j=i+1}^k(1+\Delta_j L_j)
 \le \left(1+ACe^{C(1+A)^2}\right)^k
 \le C_1e^{C_1(1+A)^2},
\]
with $C_1$ depending only on $d,M,k$. Since $s_i\le A$, $\sqrt{\eta_i}\le n^{-\gamma}$, and
$\log(k/\delta)=\log k+2\log n$, the rate envelope
\eqref{eq:rate} yields
\[
 \max_{1\le i\le k}\mathcal E_n(s_i,\delta/k,\eta_i)
 \le C e^{C(1+A)^2}(1+\log n)^{p+1/2}n^{-\gamma}.
\]
Here we used $\gamma<1/2$. Combining this bound with the Lipschitz
product estimate and $a\sum_{i=1}^k\Delta_i=aA=1-a\le1$,
we obtain
\[
 a\sum_{i=1}^k\Delta_i\mathcal E_n(s_i,\delta/k,\eta_i)
          \prod_{j=i+1}^k(1+\Delta_jL_j)
 \le C_2 e^{C_2(1+A)^2}(1+\log n)^{p+1/2}n^{-\gamma},
\]
where $C_2$ depends only on $d,M,k$.
Write $c_*=c_{d,M,k}$. For $A=c_*\sqrt{\log n}$ and all
sufficiently large $n$, $A\ge1$, so
$(1+A)^2\le4c_*^2\log n$. Choosing $4C_2c_*^2\le\gamma/2$
gives the estimation and optimization bound
\begin{align*}
 C_2e^{C_2(1+A)^2}(1+\log n)^{p+1/2}n^{-\gamma}
 &\le C_2(1+\log n)^{p+1/2}n^{-\gamma+4C_2c_*^2}\\
 &\le C_2(1+\log n)^{p+1/2}n^{-\gamma/2}.
\end{align*}
Multiplying the last expression by $(\log n)^{1/2}$ gives
a bound by $C(1+\log n)^{p+1}n^{-\gamma/2}\to0$.
By Assumption~\ref{ass:bounded}, the stopping-bias term
satisfies
\[
 a\sqrt{d+\E\left[\norm{X}^2\right]}
 \le \frac{\sqrt{d+M^2}}{1+c_*\sqrt{\log n}}
 \le \frac{\sqrt{d+M^2}}{c_*}(\log n)^{-1/2}.
\]
Both bounds hold on the event from Corollary~\ref{cor:few}
with $\delta=n^{-2}$, which proves the asserted rate and
probability.
\end{proof}

\subsubsection{Proof at the data endpoint}\label{sec:fullproof}

\begin{proof}[Proof of Theorem~\ref{thm:smooth}]

We apply the oracle inequality \eqref{eq:oracle} of
Proposition~\ref{prop:oracle} in physical time, with
$b_*(z,t)=u_*(z,0,t)$, $\omega(t)=-t$ and $s_\partial=1$.

\smallskip\noindent
\textbf{Step 1. Second derivatives of the exact mean velocity.}
Let $I=[-\epsilon/2,1+\epsilon/2]$. In physical time,
Lemma~\ref{lem:characteristics} gives
$(\Phi_{q,t})\push\law(Z_t)=\law(Z_q)$ for $q,t\in[0,1]$.
By \eqref{eq:common-target}, $u_*(z,t)=u_*(z,0,t)$ extends to $I$ via
\begin{equation}
 u_*(z,t)=\int_0^1 v(\Phi_{\tau t,t}(z),\tau t)\,\dd\tau,\qquad
 z-t u_*(z,t)=\Phi_{0,t}(z).
 \label{eq:full-exact}
\end{equation}
For bounds on derivatives, set
$A_q=D_zv(\Phi_{q,t}(z),q)$, $J_q=D_z\Phi_{q,t}(z)$, and
$\mathcal H_q=D_z^2\Phi_{q,t}(z)$. The variational equations are
\begin{align*}
 \partial_qJ_q&=A_qJ_q, & J_t&=I_d,\\
 \partial_q\mathcal H_q&=A_q\mathcal H_q+D_z^2v(\Phi_{q,t}(z),q)[J_q,J_q],
 &\mathcal H_t&=0 .
\end{align*}
Since $\norm{A_q}\le L_v$, the first equation
gives $\norm{J_q}\le e^{L_v|q-t|}$. For the second, variation
of constants bounds $\norm{\mathcal H_q}$ by
\[
 \int_{\min(q,t)}^{\max(q,t)}
 e^{L_v|q-s|}\norm{D_z^2v(\Phi_{s,t}(z),s)}
                         \norm{J_s}^2\,\dd s
 \le C(1+\norm{z})^p .
\]
The bound uses Assumption~\ref{ass:full} and
\eqref{eq:common-flow} for $\Phi$. Differentiating
$\partial_q\Phi_{q,t}=v(\Phi_{q,t},q)$ and
$\partial_t\Phi_{q,t}=-J_qv(z,t)$ yields
\begin{align*}
 \partial_{qq}\Phi_{q,t}
   &=(\partial_q v)(\Phi_{q,t},q)+A_qv(\Phi_{q,t},q),\\
 \partial_{tq}\Phi_{q,t}&=-A_qJ_qv(z,t),\\
 \partial_t J_q&=-\mathcal H_q[\cdot,v(z,t)]-J_qD_zv(z,t),\\
 \partial_{tt}\Phi_{q,t}&=-(\partial_tJ_q)v(z,t)-J_q\partial_t v(z,t).
\end{align*}
Thus the fixed-$\tau$ integrand of \eqref{eq:full-exact} has
derivatives through order two bounded by a polynomial in
$\norm{z}$ uniformly for $t$ in $I$. It defines a $C^2$ extension
of $u_*$, including at $t=0$.

\smallskip\noindent
\textbf{Step 2. Comparison in the physical-time spline class.}
Use \eqref{eq:fullfield} and the class $\mathcal C$ of
Theorem~\ref{thm:smooth} with $\mathcal B=[-R-1,R+1]^d\times I$.
By Lemma~\ref{lem:characteristics}, the population residual is
$e+t\mathcal D e$ for $e=u-u_*$. Hence \eqref{eq:energy} applies
with $\omega(t)=-t$ and $s_\partial=1$.

Let $\chi_R(z)$ and
$\chi_I(t)$ be smooth cutoffs equal to one on $[-R,R]^d$
and $[0,1]$, respectively, with supports in $[-R-1,R+1]^d$
and the interior of $I$.
Let $\chi(z,t)=\chi_R(z)\chi_I(t)$ and $f=\chi u_*$.
For $j=0,1,2$, the cutoff derivatives satisfy
$\norm{D^j\chi}_\infty\le C_j$ uniformly in $R$, with constants depending on the fixed interval $I$.
On the knot box we have $\norm{z}\le\sqrt d(R+1)$, so the
polynomial bounds established in Step 1 give
\[
\max_{0\le j\le2}\norm{D^j u_*(z,t)}\le C(1+R)^p.
\]
For space-time directions $\xi_1,\xi_2$, the product rule gives
\begin{align*}
 Df[\xi_1]
   &= D\chi[\xi_1]u_*+\chi\,Du_*[\xi_1],\\
 D^2 f[\xi_1,\xi_2]
   &=D^2\chi[\xi_1,\xi_2]u_*
     +D\chi[\xi_1]Du_*[\xi_2]+D\chi[\xi_2]Du_*[\xi_1]
     +\chi\,D^2u_*[\xi_1,\xi_2].
\end{align*}
Hence 
\[
\max_{0\le j\le2}\norm{D^j f}_\infty\le C(1+R)^p,
\]
with $f$ extended by zero outside the cutoff support.
Choose the comparison spline $u_\circ$ with coefficients
$c_j^\circ=f(hj)$ for $j\in\mathbb Z^{d+1}$. These
coefficients vanish at the fixed zero knots. For every
$1\le\alpha\le d+1$ we have
\[
 \norm{c_j^\circ}\le\norm{f}_\infty,\qquad
 \left\|\frac{c_{j+e_\alpha}^\circ-c_j^\circ}{h}\right\|
 =\left\|\int_0^1 \partial_\alpha
              f(hj+\lambda h e_\alpha)\,\dd\lambda\right\|
 \le \norm{\partial_\alpha f}_\infty .
\]
Choosing $p_0\ge p$ and $C_0$ sufficiently large gives
$u_\circ\in\mathcal C$ by \eqref{eq:spline-class}, including
the difference bounds across the boundary of $\mathcal B$.
On the inner box,
\eqref{eq:splineapprox} gives, for $c=u_\circ-u_*$,
\begin{equation}
 \norm{c(z,t)}\le C(1+R)^p h^2,\qquad
 \norm{D c(z,t)}\le C(1+R)^p h .
 \label{eq:full-comparison}
\end{equation}
The spline class has $J\le C(1+R)^d h^{-(d+1)}$ scalar
coefficients. Proposition~\ref{prop:update} gives a measurable
empirical fit with gap at most $\eta$ over this class.

\smallskip\noindent
\textbf{Step 3. Approximation, truncation, and the final coupling.}
Let $\Gamma=\max\{\norm{X},\norm{G}\}$ as in Lemma~\ref{lem:empirical}.
For $t\in[0,1]$, $\norm{Z_t}\le\Gamma$ and
$\norm{v(z,t)}\le C(1+\norm{z})$. On the inner box
$\norm{z}_\infty\le R$, \eqref{eq:full-comparison} gives
\begin{align*}
 \norm{c(z,t)}^2+\norm{t\mathcal D c(z,t)}^2
 &\le \norm{c(z,t)}^2+
    2\norm{\partial_t c(z,t)}^2
        +2\norm{D_zc(z,t)}_{\mathrm{op}}^2\norm{v(z,t)}^2\\
 &\le C(1+R)^{2p}
      \left[h^4+h^2\left(1+\sqrt d R\right)^2\right]
 \le C(1+R)^{2p+2}h^2 .
\end{align*}
Off the inner box, Lemma~\ref{lem:spline}(ii) bounds the value
and first derivatives of $u_\circ$ by $C(1+R)^p$, and Step 1
bounds those of $u_*$ by $C(1+\norm{z})^p$ after choosing a
common exponent. Thus, at $(Z_t,t)$,
\begin{align*}
 \norm{c(Z_t,t)}+\norm{Dc(Z_t,t)}
    &\le C\left[(1+R)^p+(1+\Gamma)^p\right],\\
 \norm{c(Z_t,t)}^2+\norm{t\mathcal D c(Z_t,t)}^2
    &\le C(1+\Gamma)^2
          \left[(1+R)^p+(1+\Gamma)^p\right]^2\\
    &\le C(1+R)^{2p+2}(1+\Gamma)^{2p+2}.
\end{align*}
The event $\{\norm{Z_t}_\infty>R\}$ is contained in
$\{\Gamma>R\}$ uniformly in $t$, including $t=1$. Therefore
integrating the two estimates over the uniform-time law and
using the corresponding endpoint estimate in \eqref{eq:approxnorm}
gives, for some $p'$,
\begin{align*}
 \mathfrak A^2
 &\le C(1+R)^{p'}\left[
       h^2+\E\left[(1+\Gamma)^{p'}\mathbf 1_{\{\Gamma>R\}}\right]\right]\\
 &\le C(1+R)^{p'}\left(h^2+e^{-\kappa_v R^2/2}\right)
 \le C(1+R)^{p'}\left(h^2+n^{-2}\right).
\end{align*}
The second line uses \eqref{eq:tailfull} and
$R=c_0\sqrt{\log(2n/\delta)}$ with $\kappa_v c_0^2\ge 8$.

For $D=\{\Gamma\le R\}$, Lemma~\ref{lem:empirical} gives $W=1$,
$K=\max\{1,C_0(1+R)^{p_0}\}$ and, by \eqref{eq:empirical-constants},
\[
 Q\le C(1+R)^{p_0+1},\qquad L_0\le C(1+R)^{p_0+2}/h .
\]
By \eqref{eq:field-tail}, choosing $c_0$ sufficiently large yields
\begin{align*}
 \beta \le C(1+R)^{2p_0}e^{-\kappa_v R^2/2}
       \le C e^{-\kappa_v R^2/4}\le C n^{-2},
\end{align*}
and
\begin{align*}
 nP(D^c)\le Cn e^{-\kappa_v R^2}\le\delta/2 .
\end{align*}
Substituting the bounds on $\mathfrak A^2$, $Q$, $L_0$ and $\beta$
and the bound on $J$ from Step 2 into \eqref{eq:oracle} with
confidence parameter $\delta/2$ gives, with probability at least
$1-\delta/2-nP(D^c)\ge 1-\delta$,
\begin{align*}
 \norm{\widehat u-u_*}_\partial^2
 &\le C\eta+C(1+R)^p
 \left[h^2+n^{-2}
 +\frac{h^{-(d+1)}\log\left(3+C n(1+K)(1+L_0)\right)
          +\log(4/\delta)}{n}\right].
\end{align*}
Let $N=1+\log(2n/\delta)$ and $\gamma=1/(d+3)$.
Since $R=c_0\sqrt{N-1}$ and $h^{-1}\le2n^\gamma$, we have
\begin{align*}
 (1+R)^p&\le (1+c_0)^p N^{p/2},\\
 1+K&\le C N^{p_0/2},\qquad
 1+L_0\le C n^\gamma N^{(p_0+2)/2}.
\end{align*}
Consequently the logarithm from the covering number satisfies
\begin{align*}
 \log\left(3+C n(1+K)(1+L_0)\right)
 &\le\log\left(3+C n^{1+\gamma} N^{p_0+1}\right)\\
 &\le C+(1+\gamma)\log n+(p_0+1)\log N
 \le C N .
\end{align*}
Using $h^2\le n^{-2\gamma}$,
$h^{-(d+1)}/n\le 2^{d+1}n^{-2\gamma}$ and
$\log(4/\delta)\le2\log(2/\delta)$ now gives
\begin{equation}
 \norm{\widehat u-u_*}_\partial^2
 \le C\eta+C N^{p/2+1}
       \left(n^{-2\gamma}+\frac{\log(2/\delta)}{n}\right).
 \label{eq:full-endpoint-error}
\end{equation}

Fix the fitted field and use the same independent Gaussian $G$ to
define
\[
 \widehat Z_0=G-\widehat u(G,0,1),\qquad
 Z_0^*=G-u_*(G,0,1)=\Phi_{0,1}(G).
\]
By \eqref{eq:full-exact} and Lemma~\ref{lem:characteristics},
$\law(Z_0^*\mid\widehat u)=\mu$. The conditional joint law of
$(\widehat Z_0,Z_0^*)$ is therefore an admissible coupling, and
\begin{align*}
 \mathcal W_2^2\left(\law(\widehat Z_0\mid\widehat u),\mu\right)
 &\le \E\left[\norm{\widehat Z_0-Z_0^*}^2\mid\widehat u\right]\\
 &=\E\left[\norm{\widehat u(G,0,1)-u_*(G,0,1)}^2\mid\widehat u\right]\\
 &=\norm{\widehat u-u_*}_\partial^2 .
\end{align*}
The last equality uses $s_\partial=1$ and $\nu_1=\mathcal N(0,I_d)$
in physical time. Taking square roots in \eqref{eq:full-endpoint-error}
and renaming the logarithmic exponent proves \eqref{eq:smooth}.
\end{proof}

\subsection{Full-interval regularity for Gaussian location mixtures}\label{sec:mixtures}

We return to the \hyperref[par:gaussian-mixtures]{Gaussian location mixtures}
$X=Q+\xi$ introduced in Section~\ref{sec:preliminaries}. The next
proposition verifies the regularity needed for the direct step in
Theorem~\ref{thm:smooth}.

\begin{proposition}[Gaussian location mixtures]\label{prop:mixture-regularity}
Let $X=Q+\xi$, where $\norm{Q}\le R_0$ almost surely and
$\xi\sim\mathcal N(0,\Sigma)$ with $\Sigma$ positive definite.
Suppose that $Q,\xi,G$ are mutually independent.
Then the velocity $v$ in \eqref{eq:interpolation} admits a $C^2$
extension to $\R^d\times(-1,2)$ satisfying
\begin{equation}
 \norm{D_zv(z,t)}\le C,\qquad
 \max_{0\le j\le2}\norm{D^jv(z,t)}\le C(1+\norm{z})^2
 \quad (z\in\R^d,\ -1<t<2),
 \label{eq:mixture-regularity}
\end{equation}
where $C$ depends only on $d,R_0$ and $\Sigma$.
In particular, Assumption~\ref{ass:full} holds with $\epsilon=1$ and $p_v=2$.
\end{proposition}

\begin{proof}
To control the velocity at both endpoints, let
$c_t=1-t$, $C_t=c_t^2\Sigma+t^2 I_d$ and $B_t=tI_d-c_t\Sigma$.
Use \eqref{eq:interpolation} for $-1<t<2$. Conditional on $Q=q$,
the pair $(V,Z_t)$
is jointly Gaussian with means $-q,c_tq$, cross-covariance $B_t$ and
$\Cov(Z_t\mid Q=q)=C_t$. The Gaussian conditioning formula gives
\[
 \E[V\mid Z_t=z,Q=q]=-q+B_tC_t^{-1}(z-c_tq).
\]
Since $C_t+c_tB_t=tI_d$, averaging over the conditional law of
$Q$ given $Z_t=z$ yields
\begin{equation}
 v(z,t)=B_tC_t^{-1}z-tC_t^{-1}m(z,t),\qquad
 m(z,t)=\E[Q\mid Z_t=z].
 \label{eq:mixture-velocity}
\end{equation}
By Bayes' formula for $Z_t\mid Q=q\sim\mathcal N(c_tq,C_t)$,
\begin{equation}
 \begin{aligned}
 P(z,t,q)&=c_t\ip{C_t^{-1}z}{q}
          -\frac12 c_t^2\ip{C_t^{-1}q}{q},\\
 A(z,t)&=\E\left[e^{P(z,t,Q)}\right],\qquad N(z,t)=\E\left[Qe^{P(z,t,Q)}\right],
 \qquad m(z,t)=N(z,t)/A(z,t).
 \end{aligned}
 \label{eq:mixture-posterior}
\end{equation}
For all real $t$, $C_t\succeq \frac12\min\{1,\lambda_{\min}(\Sigma)\}I_d$
since $c_t^2+t^2\ge1/2$. Thus \eqref{eq:mixture-velocity}
and \eqref{eq:mixture-posterior} extend $v$ to $-1<t<2$.
The matrix $C_t$ is invertible on $[-1,2]$, so smoothness of matrix
inversion and compactness give
\begin{equation}
 \max_{0\le j\le 2}\sup_{-1\le t\le 2}
 \left(\norm{\partial_t^j(B_tC_t^{-1})}
       +\norm{\partial_t^j(tC_t^{-1})}+\norm{\partial_t^j C_t^{-1}}\right)
 \le C .
 \label{eq:mixture-matrices}
\end{equation}
The integrands in \eqref{eq:mixture-posterior}
and their derivatives through order two are bounded on compact sets in
$(z,t)$ uniformly for $\norm{q}\le R_0$. We may therefore differentiate
under the expectations. Since $\nabla_zP=c_tC_t^{-1}q$, the quotient rule gives
\[
 D_zm(z,t)=\frac{D_zN-m(\nabla_z A)^\top}{A}
 =c_t\left(\E\left[QQ^\top\mid Z_t=z\right]-mm^\top\right)C_t^{-1}.
\]
Since $\norm{\Cov(Q\mid Z_t=z)}\le \E[\norm{Q}^2\mid Z_t=z]\le R_0^2$,
differentiating \eqref{eq:mixture-velocity} in $z$ and using
\eqref{eq:mixture-matrices} gives
\[
 \norm{D_zv(z,t)}
 \le \norm{B_tC_t^{-1}}+|tc_t|R_0^2\norm{C_t^{-1}}^2\le C .
\]

For the full derivative $D=(D_z,\partial_t)$, \eqref{eq:mixture-matrices}
and the expression for $P$ in \eqref{eq:mixture-posterior} give
$\norm{D^jP(z,t,q)}\le C(1+\norm{z})$ for $j=1,2$, $\norm{q}\le R_0$
and $-1<t<2$.
Using $De^P=e^PDP$ and $D^2e^P=e^P(D^2P+DP\otimes DP)$ gives
\[
 \norm{D^j N(z,t)}+\norm{D^j A(z,t)}
 \le C(1+\norm{z})^j A(z,t),\qquad j=1,2.
\]
Differentiating $N=Am$ in \eqref{eq:mixture-posterior} and using
$A>0$ and $\norm{m}\le R_0$ yields
\begin{equation}
\begin{aligned}
 \norm{Dm}&\le A^{-1}\bigl(\norm{DN}+R_0\norm{DA}\bigr)
              \le C(1+\norm{z}),\\
 \norm{D^2m}&\le A^{-1}\bigl(\norm{D^2N}+R_0\norm{D^2A}
                   +2\norm{DA}\norm{Dm}\bigr)\le C(1+\norm{z})^2 .
\end{aligned}
\label{eq:mixture-mean-derivatives}
\end{equation}
By the product rule in \eqref{eq:mixture-velocity} and
\eqref{eq:mixture-matrices}--\eqref{eq:mixture-mean-derivatives},
\[
 \max_{0\le j\le2}\norm{D^jv(z,t)}
 \le C\left(1+\norm{z}+\norm{m}+\norm{Dm}+\norm{D^2m}\right)
 \le C(1+\norm{z})^2 .
\]
This proves \eqref{eq:mixture-regularity}.
\end{proof}

\section{Conclusion}

MeanFlow model learns to move a noise sample to a chosen destination in
one step. We showed how the accuracy of that step depends on the
amount of training data, the ability of the model to represent the
mean velocity, and how closely the fitted model satisfies the
training equation. For the spline networks studied here, the last
of these quantities can be checked directly on the training sample.

For data with bounded support, stopping just short of the data
endpoint makes the map easier to estimate but leaves some noise
in the output. As more training data become available, we can move
the destination closer to the endpoint. With sufficient training
accuracy, the generated distribution then converges to the data
distribution, even when the latter has no density. The error
bound decreases logarithmically with sample size for both one
step and a fixed number of steps.

Under our assumptions, the regularity of the instantaneous
velocity implies the tail bound used in the analysis. A single
learned step reaches the data endpoint, and the error bound decreases
at a polynomial rate, up to logarithmic factors, provided the
training error is sufficiently small. Our analysis leaves open
how quickly a training algorithm can attain the required accuracy.

\bibliographystyle{alpha}
\bibliography{references}

\end{document}